\documentclass[10pt,twocolumn,letterpaper]{article}

\usepackage[pagenumbers]{cvpr}

\ifdefined\XeTeXversion
  \usepackage[OT1]{fontenc}
\fi

\usepackage{cuted}
\usepackage{currfile}
\usepackage{caption}
\usepackage{graphicx}
\usepackage{booktabs}
\usepackage{colortbl}
\usepackage{tabularx}
\usepackage{multirow}
\usepackage{amsmath,amssymb}
\usepackage{bm}
\usepackage{xspace}
\usepackage[inline]{enumitem}
\usepackage{tikz}
\usetikzlibrary{arrows.meta,positioning,fit,backgrounds,calc,shapes.misc}

\definecolor{ourblue}{HTML}{2A78D6}
\definecolor{ourdark}{HTML}{184F95}
\definecolor{ourlight}{HTML}{EAF2FC}
\definecolor{textorange}{HTML}{EB6834}
\definecolor{rewritegreen}{HTML}{1BAF7A}
\definecolor{inkgray}{HTML}{52514E}
\definecolor{mutedgray}{HTML}{8A8984}
\definecolor{panelgray}{HTML}{F3F2EF}

\newcommand{\sig}{\ensuremath{^\dagger}}
\newcommand{\ours}{Prax\xspace}

\newcommand{\cond}{c}
\newcommand{\plan}{\bm{z}}
\newcommand{\video}{\bm{x}}

\newcommand{\takeawaybox}[1]{%
  \par\smallskip\noindent\colorbox{ourlight}{\parbox{\dimexpr\linewidth-2\fboxsep\relax}{\small #1}}\par\smallskip}

\AtBeginDocument{%
  \crefname{appendix}{Appendix}{Appendices}%
  \Crefname{appendix}{Appendix}{Appendices}%
}

\newcommand\blfootnote[1]{%
  \begingroup
  \renewcommand\thefootnote{}\footnote{#1}%
  \addtocounter{footnote}{-1}%
  \endgroup
}

\definecolor{cvprblue}{rgb}{0.21,0.49,0.74}
\usepackage[pagebackref,breaklinks,colorlinks,allcolors=cvprblue]{hyperref}

\usepackage{booktabs}
\usepackage{array}
\usepackage{tabularx}

\newcolumntype{Y}{>{\centering\arraybackslash}X}

\title{Plan Where You Can Predict:\\
Continuous Visual Semantics for Video Generation}

\author{%
\textbf{Ye Tian}$^{1}$,\quad
\textbf{Chao Tang}$^{1}$,\quad
\textbf{Qingyu Shi}$^{1}$,\quad
\textbf{Wanggui He}$^{2}$,\quad
\textbf{Mushui Liu}$^{2}$, \\[2pt]
\textbf{Aixi Zhang}$^{2}$,\quad
\textbf{Jason Li}$^{3}$,\quad
\textbf{Hao Jiang}$^{2}$,\quad
\textbf{Yunhai Tong}$^{1\dagger}$ \\[4pt]
{\normalfont $^{1}$Peking University \qquad $^{2}$Alibaba Group \qquad $^{3}$Nanyang Technological University} \\[5pt]
{\normalfont\small
\renewcommand{\arraystretch}{1.15}%
\begin{tabular}{@{}c@{\hspace{0.42em}}l@{\hspace{0.45em}}l@{}}
  \raisebox{-0.2em}{\includegraphics[height=1.05em]{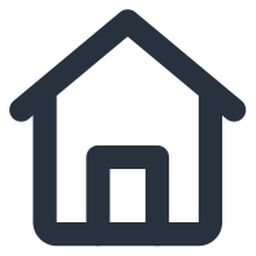}} &
  Project Page: &
  \href{https://multimedia-semantic-analytics-lab.github.io/Prax/}{\texttt{\color{ourdark}https://multimedia-semantic-analytics-lab.github.io/Prax/}} \\
  \raisebox{-0.2em}{\includegraphics[height=1.05em]{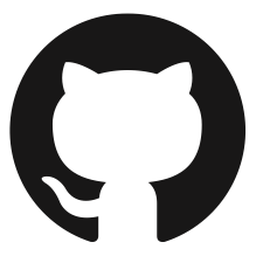}} &
  GitHub: &
  \href{https://github.com/Multimedia-Semantic-Analytics-Lab/Prax}{\texttt{\color{ourdark}https://github.com/Multimedia-Semantic-Analytics-Lab/Prax}} \\
  \raisebox{-0.2em}{\includegraphics[height=1.05em]{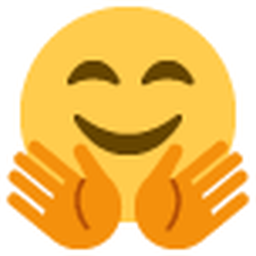}} &
  Model: &
  \href{https://huggingface.co/tyfeld/Prax}{\texttt{\color{ourdark}https://huggingface.co/tyfeld/Prax}}
\end{tabular}}
}

\begin{document}
\maketitle
\begin{strip}
\centering
\includegraphics[width=\linewidth]{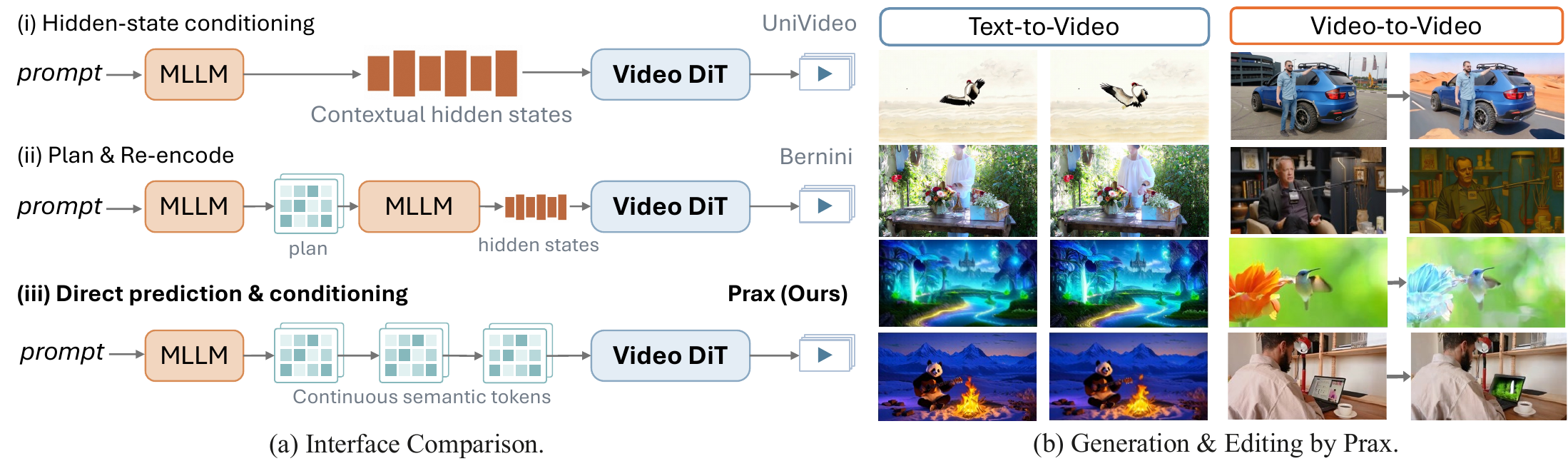}
\par
\captionsetup{hypcap=false}
\captionof{figure}{\textbf{Direct continuous semantic prediction for video generation and editing.}
(a)~\textbf{Interface comparison.}
(i)~UniVideo~\cite{wei2025univideo} conditions the video DiT on contextual MLLM hidden states.
(ii)~Bernini~\cite{bernini2026} predicts a plan and re-encodes it into hidden states for conditioning.
(iii)~\ours directly predicts continuous semantic tokens and uses them to condition the video DiT.
(b)~\textbf{Generation \& Editing by Prax.}
Representative outputs of \ours on text-to-video generation (left) and instruction-guided video-to-video editing (right).}
\captionsetup{hypcap=true}
\label{fig:teaser}
\end{strip}

\begin{abstract}
Text-to-video diffusion models rely on prompts that often leave scene layout and motion underspecified.\blfootnote{$^{\dagger}$Corresponding author.}
We propose \textbf{\ours}, a framework where a multimodal large language model (MLLM) autoregressively predicts continuous visual tokens as direct conditioning for a video diffusion transformer.
This direct interface avoids both quantization error and secondary MLLM re-encoding.
Our key observation is that high-dimensional vision features provide strong oracle guidance, yet lose much of that benefit when predicted from text.
We therefore learn a compact channel bottleneck to trade minimal oracle fidelity for much stronger predictability.
Within this space, teacher forcing trains on reference
histories, whereas inference relies on sampled predictions.
Perturbing training histories narrows this gap, but fixed
reference targets may conflict with valid choices in the
altered history.
We therefore introduce \emph{History-Adaptive Supervision (HAS)},
which shifts the next-group target by the preceding group's
feature residual, preserving the local reference increment.
We further introduce \emph{Temporal Semantic Alignment} (TSA) to couple sampling noise across groups and inject temporal positions into cross-attention, and post-train the predictor with rewards on synthesized videos.
With a 5B synthesizer, \ours reaches 82.83 Semantic Score and 27.93 Overall Consistency on VBench. It also extends naturally to instruction-guided video editing, achieving 3.26 on OpenVE-Bench and remaining competitive with several larger unified models.
\end{abstract}
\section{Introduction}
\label{sec:intro}

Video diffusion models synthesize realistic motion from text prompts~\cite{yang2025cogvideox,kong2024hunyuanvideo,wan2025wan}.
But text descriptions are inherently underspecified.
A prompt describes high-level intent, but rarely specifies exact spatial layouts, object trajectories, or event progression.
Prompts that require physical reasoning or commonsense inference (e.g., predicting the visual consequence of an action) remain challenging for current models~\cite{sun2025t2vcompbench,chen2026t2vworldbench,wu2026worldreasonbench}.
Prompt rewriting can expand the text description~\cite{wan2025wan,ji2024promptavideo}, but the expanded text still reaches the video synthesizer through a text encoder.
Text embeddings are abstract and spatially ungrounded; they cannot provide the dense, frame-level visual structure needed for synthesis.

How should a multimodal large language model (MLLM) convey visual structure to the synthesizer?
\Cref{fig:teaser}(a) compares three interfaces.
UniVideo~\cite{wei2025univideo} conditions the synthesizer on contextual hidden states without generating explicit visual content.
Bernini~\cite{bernini2026} predicts a continuous semantic plan, but requires a second MLLM pass to re-encode the sequence for conditioning.
In this work, we propose \textbf{\ours}, a direct continuous interface.
An MLLM autoregressively predicts a temporal sequence of continuous semantic tokens, and the video diffusion transformer uses these tokens directly as conditioning.
This direct pathway bypasses discrete codebooks and removes the extra MLLM encoding pass.

Pretrained visual features provide strong guidance for diffusion models~\cite{yu2025repa,zheng2025rae}.
In our setting, these features must be predicted by an MLLM from text.
This introduces a trade-off between representation fidelity and autoregressive predictability.
High-dimensional oracle features preserve fine details, but are difficult to predict only from text.
Compressing features through a compact 512-dimensional channel bottleneck incurs only a slight oracle fidelity cost while reducing Fréchet Video Distance (FVD) with predicted tokens by about 17\% (\cref{sec:method_space}).
Our core principle is to \textbf{plan where you can predict}: we select a compact semantic space that balances visual detail with predictability.

In this prediction space, lower validation loss does not reliably yield better videos.
This motivates examining the training–inference discrepancy. Teacher forcing uses reference histories, and inference
uses sampled histories.
Training with perturbed histories~\cite{yu2026raear} reduces this discrepancy,
but unchanged reference targets may conflict with valid
choices in the altered history, as video generation is one-to-many. 
We propose \emph{History-Adaptive Supervision} (HAS) to address this issue.
Instead of using fixed targets, HAS propagates the prediction residual from the previous group to shift the next target.
This supervises the intended temporal increment while preserving the local reference increment.

Semantic conditioning outperforms text-only baselines on most metrics, but initial models trail on temporal consistency.
We identify two causes: independent noise across autoregressive steps introduces spatial jitter, and standard cross-attention lacks temporal coordinates for semantic groups.
We introduce \emph{Temporal Semantic Alignment} (TSA) to address both issues:
(i)~\emph{coupled semantic sampling} shares noise draws across temporal groups to encourage smooth progression;
(ii)~\emph{time-aware semantic attention} uses temporal rotary position embeddings (RoPE) to bind each semantic group to its video timestamp.
Finally, we post-train the predictor with rewards evaluated on synthesized videos, aligning feature-space prediction with perceptual quality.

We evaluate \ours on text-to-video (T2V) generation and instruction-guided video-to-video (V2V) editing (see \Cref{fig:teaser}(b) for qualitative examples).
On VBench and T2V-CompBench, continuous semantic conditioning consistently outperforms text-only and continued-training baselines, with pronounced gains on semantic alignment and compositional prompts.
\ours extends directly to instruction-guided V2V editing on OpenVE-Bench, demonstrating broad applicability across visual generation tasks.

\noindent In summary, our main contributions are:
\begin{enumerate}[leftmargin=*,itemsep=1pt,topsep=2pt]
\item We propose a continuous semantic interface between an MLLM and a video diffusion transformer, highlighting the trade-off between visual fidelity and predictability.
\item We introduce History-Adaptive Supervision (HAS) to adapt next-group targets to perturbed histories by preserving local reference feature increments.
\item We introduce Temporal Semantic Alignment (TSA), which couples sampling noise with embedding temporal positions to improve temporal coherence.
\item We demonstrate consistent improvements across T2V and V2V benchmarks, showing that continuous visual semantics enhance both compositional video generation and instruction-guided editing.
\end{enumerate}

\begin{figure*}[t]
\centering
\includegraphics[width=\textwidth]{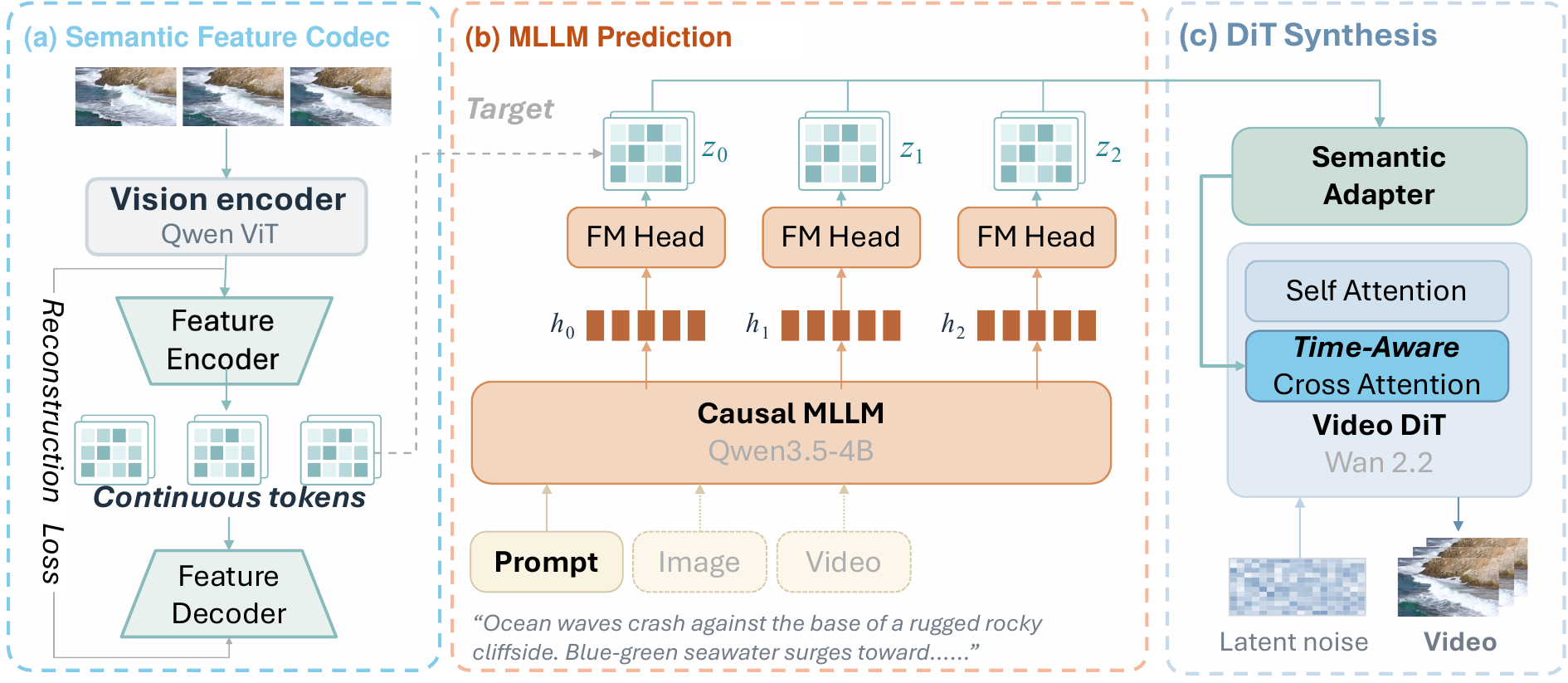}
\caption{\textbf{Semantic prediction space, MLLM prediction, and DiT synthesis.}
(a) A feature encoder-decoder maps video-derived vision features into a continuous semantic prediction space.
(b) A causal MLLM conditions a shared per-token flow-matching head to predict successive temporal semantic groups.
(c) A semantic adapter projects the semantic tokens into the video DiT's time-aware cross-attention.}
\label{fig:pipeline}
\end{figure*}

\section{Related Work}
\label{sec:related_work}

\paragraph{Semantic planning for visual generation.}
Semantic planners connect language models to diffusion renderers through predicted visual representations, which can be discrete tokens or continuous features.
For image generation, X-Omni~\cite{geng2025xomni} and GLM-Image~\cite{zai2026glmimage} use language models to autoregressively predict discrete visual tokens.
For video, Plan-X~\cite{huang2025planx}, LanDiff~\cite{yin2025landiff} and Vega~\cite{wang2026vega} predict compact semantic tokens.
Plan-X uses planner hidden states as the DiT condition in its final joint training stage.
BiVidGen~\cite{ding2026bividgen} compares discrete and continuous interfaces and favors discrete causal prediction under its training budget.
Continuous alternatives include Divot~\cite{ge2025divot}, which models video-token distributions with a Gaussian mixture model, and Nexus-Gen~\cite{zhang2025nexusgen}, which predicts image embeddings with prefilled autoregression.
Bernini~\cite{bernini2026} predicts continuous ViT embeddings through masked generation, then re-encodes them with the MLLM to obtain renderer conditions.
\ours directly conditions the synthesizer on continuous features sampled autoregressively over time.
Our study focuses on their predictability, consistency under sampled histories and temporal interpretation by the synthesizer.
Additional related work is provided in \cref{sec:supp_related_work}.

\section{Preliminaries}
\label{sec:prelim}

Given a text prompt \(c\), we predict a continuous semantic sequence
\(\bm{z}=(\bm{z}_{0},\ldots,\bm{z}_{G-1})\) and synthesize a
video \(\bm{x}\) conditioned on \(c\) and \(\bm{z}\).
Here, \(G\) is the number of temporal groups, and each group
\(\bm{z}_{g}\in\mathbb{R}^{N\times d_{z}}\) contains \(N\) spatial
tokens of width \(d_{z}\).
Let \(\bm{z}_{<g}=(\bm{z}_{0},\ldots,\bm{z}_{g-1})\) denote
the preceding groups, with \(\bm{z}_{<0}=\varnothing\).
For text-to-video generation, the joint distribution factorizes as
\begin{equation}
  p(\bm{x},\bm{z}\mid c)
  = p_{R}(\bm{x}\mid\bm{z},c)
    \prod_{g=0}^{G-1}p_{P}(\bm{z}_{g}\mid\bm{z}_{<g},c).
  \label{eq:joint-factorization}
\end{equation}
Here $p_P$ is the semantic predictor and $p_R$ is the video synthesizer.
For video-to-video editing, the source clip and instruction condition both the predictor and synthesizer, and the predictor generates the target semantic sequence.

The predictor uses an MLLM to encode the prompt and preceding groups, and a shared per-token head to sample continuous features~\cite{li2024mar}. With reference histories, the head learns a velocity field $v_\theta$ by flow matching~\cite{lipman2023flow,liu2023flow}. For $t\sim\mathcal U(0,1)$ and $\bm\epsilon\sim\mathcal N(0,I)$, the objective is
\begin{equation}
\begin{aligned}
\plan_g^{(t)}&=t\plan_g+(1-t)\bm\epsilon,\\
\mathcal L_{\mathrm{FM}}
&=\mathbb E\left\|
v_\theta(\plan_g^{(t)},t\mid\plan_{<g},\cond)
-(\plan_g-\bm\epsilon)\right\|^2 .
\end{aligned}
\label{eq:fm}
\end{equation}
At inference, the head integrates this field from noise to data and feeds each sampled group back into the predictor.

The synthesizer denoises video VAE latents with a diffusion transformer.
In cross-attention, video latent tokens supply the queries.
A semantic adapter projects the semantic tokens, which are concatenated with the text embeddings to form the keys and values.
We call tokens extracted from target videos \emph{oracle semantic tokens} and those sampled by the predictor \emph{predicted semantic tokens}.

\section{Method}
\label{sec:method}
\label{sec:analysis}

We first choose a semantic space for prediction (\cref{sec:method_space}). We then adapt supervision to perturbed histories (\cref{sec:target_prop}), align semantic groups across time during sampling and synthesis (\cref{sec:temporal_alignment}), and post-train the predictor with rewards from synthesized videos (\cref{sec:reward_posttraining}).

\subsection{Choosing the semantic prediction space}
\label{sec:method_space}
\label{sec:ladder}

\begin{figure}[ht]
\centering
\includegraphics[width=\columnwidth]{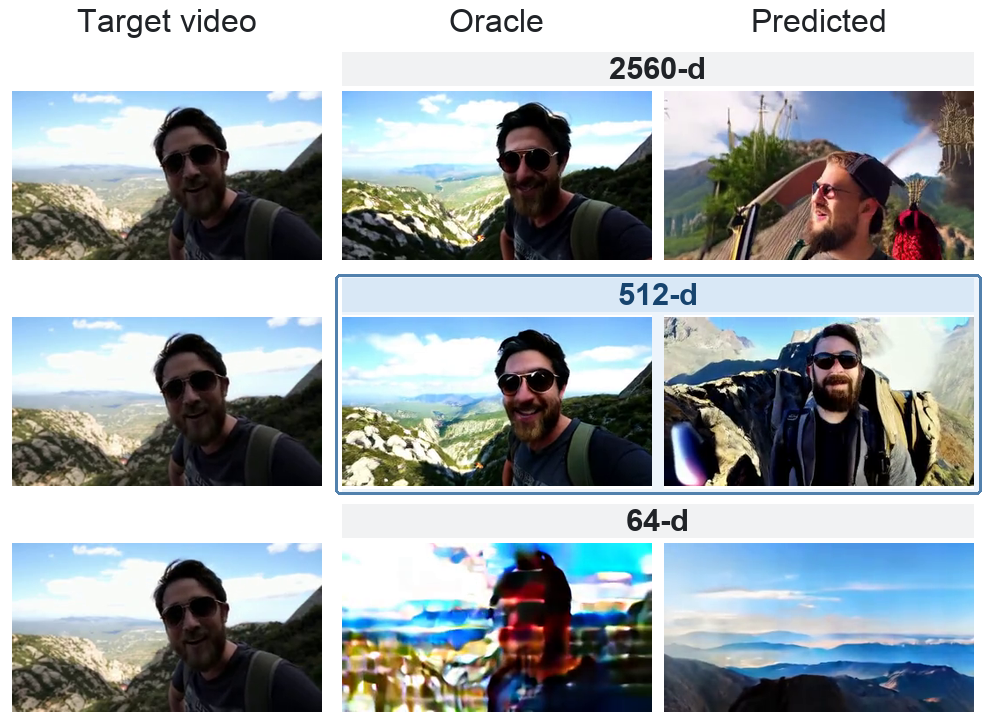}
\caption{\textbf{Qualitative comparison across feature dimensions.} Oracle videos are synthesized from target videos' tokens; predicted videos are synthesized from generated tokens.}
\label{fig:dimension_examples}
\end{figure}

We first instantiate \ours with Qwen3.5-4B~\cite{qwen3.5} as the semantic predictor and Wan2.2-TI2V-5B~\cite{wan2025wan} as the video synthesizer.
In a controlled study on 4,000 clips, we use the original vision features as prediction targets. 
For each temporal group, the Qwen vision encoder maps a sampled frame pair to post-merger features $\bm f_g\in\mathbb R^{N\times2560}$. 
We train the predictor with autoregressive flow matching and adapt the synthesizer to condition on these features.

These original features provide strong guidance when extracted from the target video, but much of that benefit is \textbf{lost when predicted}. 
In the 2,560-dimensional setting (top row of \cref{fig:dimension_examples}), the video synthesized from predicted tokens differs visibly from both the target and the video synthesized from oracle tokens.
This motivates a prediction space that \textit{preserves useful visual information while being easier to model} from the prompt and preceding groups.

We introduce a channel bottleneck with a feature codec~\cite{bai2025semanticgen}. The \emph{Feature Encoder}  applies a per-token MLP $C_\phi$ followed by fixed RMS normalization. A mirrored \emph{Feature Decoder} $D_\psi$ reconstructs the original features. 
\begin{equation}
\plan_g=\operatorname{RMSNorm}\!\big(C_\phi(\bm f_g)\big),
\qquad \hat{\bm f}_g=D_\psi(\plan_g).
\label{eq:plan_codec}
\end{equation}
The bottleneck reduces the channel width to $d_z$ while preserving the spatial grid. We train the codec to reconstruct $\bm f_g$ from $\plan_g$ and to support denoising with a frozen synthesizer. The denoising loss reaches the codec through the learned semantic adapter $\phi_z$ (\cref{fig:pipeline}(c)), which projects the compressed tokens into the synthesizer. We freeze the codec before predictor training. During generation, the synthesizer receives the predicted tokens through the same type of adapter, bypassing the feature decoder.

\begin{figure}[ht]
\centering
\includegraphics[width=\columnwidth]{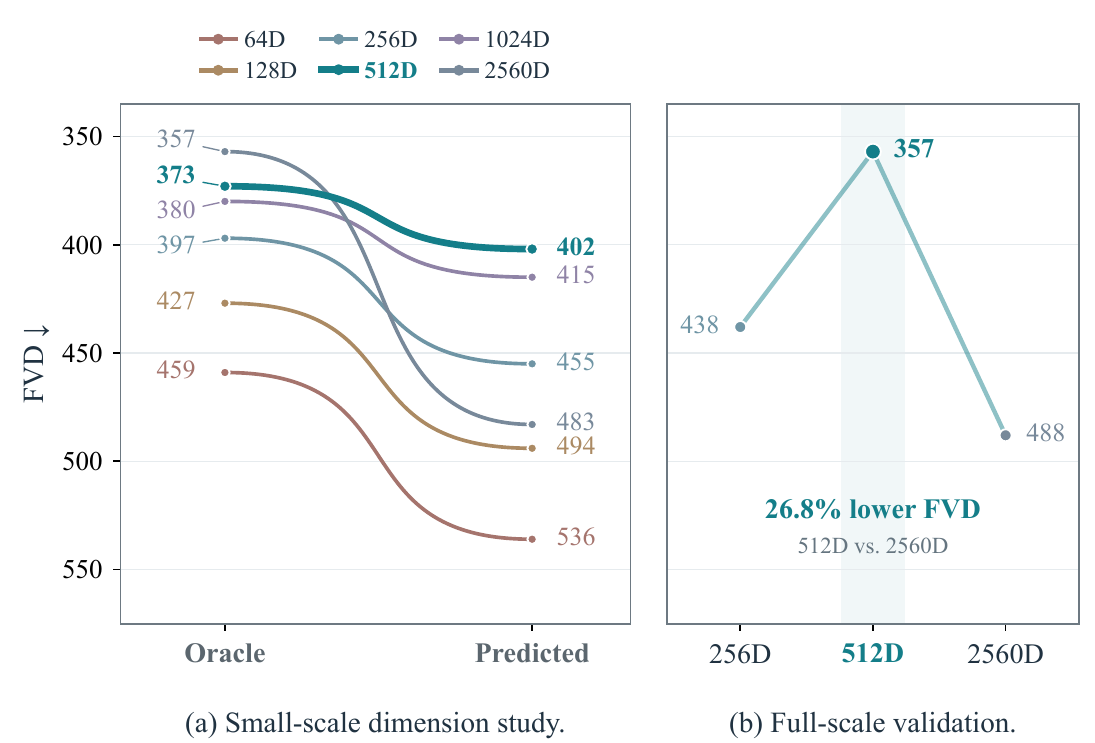}
\caption{\textbf{Selecting the semantic prediction space.}
    (a) Small-scale comparison across feature dimensions.
    Oracle tokens are extracted from target videos,
    whereas predicted tokens are generated from text. (b) Full-scale validation confirms this advantage.}
\label{fig:analysis_fvd}
\end{figure}

We first compare feature dimensions $d_z \in \{64, 128, 256, 512, 1024\}$ against the original 2560-dimensional features in a controlled study on 4,000 training clips, evaluating FVD on
500 held-out clips. As shown in \cref{fig:analysis_fvd}(a), the original features achieve the lowest oracle FVD (357), but their advantage does not carry over to predicted conditioning.
A 512-dimensional bottleneck slightly increases oracle FVD to 373 while reducing predicted FVD from 483 to 402. More aggressive compression degrades both oracle and predicted performance.

We further evaluate representative dimensions under the full-scale training setup. As shown in \cref{fig:analysis_fvd}(b), the
512-dimensional representation achieves the lowest FVD compared to other dimensions. Its advantage persists at the larger
training scale, supporting moderate compression
as a practical choice for semantic prediction.
We use $d_z=512$ in the remaining experiments.

\takeawaybox{\textbf{Takeaway 1.} Moderate compression balances predictability and fidelity.}

\subsection{History-adaptive supervision}
\label{sec:target_prop}

After selecting the semantic space for prediction and conditioning, we scale up training using the full dataset and compute budget. Throughout training, we evaluate checkpoints using both validation loss and the quality of the synthesized videos. Across checkpoints (detailed in \cref{sec:supp_probes}), \textbf{lower validation loss does not reliably translate into better video quality}.

One possible explanation is the mismatch between training and inference in the teacher-forced flow-matching baseline. The objective in \cref{eq:fm} conditions on reference histories during training. At inference, the predictor instead conditions on its own sampled groups.

Perturbed-history training reduces this discrepancy, but
fixed reference targets may conflict with the altered history.
For example, given the prompt “a person eats an apple,” a sampled semantic sequence may depict a green apple and the reference may depict a red one. Both satisfy the prompt, yet a continuation that keeps the apple green can incur a higher loss against the red-apple target. Pairing the sampled history with the unchanged next group can therefore teach the predictor to undo a valid choice it made earlier.

\begin{figure*}[t]
\centering
\includegraphics[width=\textwidth]{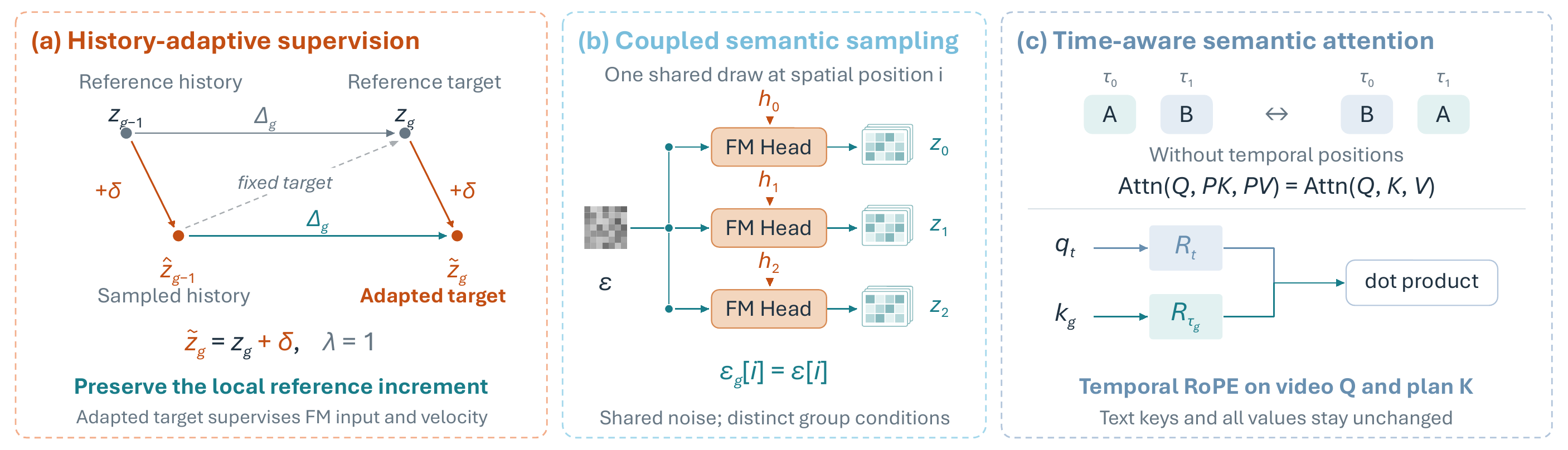}
\caption{\textbf{History-adaptive supervision and temporal semantic alignment.}
(a) HAS transfers the preceding group's feature residual to the next target, preserving the local reference increment at $\lambda=1$.
(b) Coupled sampling initializes corresponding spatial positions with one shared noise draw.
(c) Temporal RoPE acts on video queries and semantic keys, making content--time assignments visible to attention.}
\label{fig:method_story}
\end{figure*}

We propose \textbf{History-Adaptive Supervision} (HAS) to adapt the next-group target to a history perturbed by the predictor's own samples, as illustrated in \cref{fig:method_story}(a).
We construct histories by partial resampling: selected reference tokens are mixed with Gaussian noise at random flow times and integrated toward data with the predictor's flow head.
These samples replace the selected tokens; the others remain unchanged.
This exposes the predictor to its own predictions without a full sequential rollout.

HAS assumes locally that the reference feature increment
remains applicable to the perturbed preceding group.
Let $\hat\plan_{<g}$ denote the perturbed history, $\hat\plan_{g-1}$ its most recent group, and $i$ a spatial position.
We transfer the preceding group's residual to the next target:
\begin{equation}
\begin{aligned}
\bm\delta_{g-1}[i]&=\hat\plan_{g-1}[i]-\plan_{g-1}[i],\\
\tilde\plan_g[i]&=\plan_g[i]+\lambda\bm\delta_{g-1}[i],
\qquad g\ge1 .
\end{aligned}
\label{eq:target_prop}
\end{equation}
The coefficient $\lambda$ controls residual transfer; at $\lambda=1$, the adjusted target preserves the reference increment:
\begin{equation}
\tilde\plan_g[i]-\hat\plan_{g-1}[i]
=\plan_g[i]-\plan_{g-1}[i].
\label{eq:target_increment}
\end{equation}
The transferred residual can include prediction errors as well as valid variations; its fixed-grid approximation is limited by large motion or changing correspondences.

For $g\ge1$, the adjusted target defines both the noisy input and the velocity supervision:
\begin{equation}
\begin{aligned}
\tilde\plan_g^{(t)}&=t\tilde\plan_g+(1-t)\bm\epsilon,\\
\mathcal L_{\mathrm{HAS}}&=\mathbb E\Big\|
v_\theta\big(\tilde\plan_g^{(t)},t\mid\hat\plan_{<g},\cond\big)\\
&\hspace{3.7em}-(\tilde\plan_g-\bm\epsilon)\Big\|^2 .
\end{aligned}
\label{eq:has_fm}
\end{equation}

In our training runs, HAS stabilizes autoregressive training and consistently improves video quality as we scale up the training data.

\takeawaybox{\textbf{Takeaway 2.} Adapting the next training target to earlier predictions helps the model continue a valid sequence even when it differs from the reference.}

\subsection{Temporal semantic alignment}
\label{sec:temporal_alignment}

As we scale up training, semantic conditioning begins to outperform the text-only baseline on most VBench metrics, with a small deficit on temporal metrics. We address this gap with \textbf{Temporal Semantic Alignment} (TSA) at two points in the pipeline. \emph{Coupled semantic sampling} shares noise across groups, and \emph{time-aware semantic attention} tells the synthesizer when each group occurs.

\paragraph{Coupled semantic sampling.}
\label{sec:corr_noise}
\label{sec:temporal}

We first ask how strongly the preceding groups constrain the next prediction. We sample a reference prediction with a fixed prompt, history, and initial noise, then regenerate the next group by changing one input at a time. We measure the change from the reference as the mean cosine distance between corresponding tokens. In our diagnostic probe (detailed in \cref{sec:supp_probes}), redrawing the initial noise gives a change of 0.30, and replacing the history with one from another clip gives 0.29. \textbf{Redrawing noise changes the next group about as much as replacing its history.} Next-group prediction thus remains sensitive to independent noise despite autoregressive context.

To limit variation from independent draws, we give successive groups a shared noise component, as illustrated in \cref{fig:method_story}(b).
At spatial position $i$, let $\bm\epsilon^{\mathrm{base}}[i]\sim\mathcal N(0,I)$ be shared across groups, and draw $\bm\xi_g[i]\sim\mathcal N(0,I)$ independently of this shared draw and of one another.
For $\rho\in[0,1]$, we initialize the flow head with
\begin{equation}
\bm\epsilon_g[i]
=\rho\bm\epsilon^{\mathrm{base}}[i]
+\sqrt{1-\rho^2}\,\bm\xi_g[i].
\label{eq:corr_noise}
\end{equation}
Each group's noise retains a standard-normal marginal.
We use \textbf{fully shared noise} ($\rho=1$): corresponding spatial positions start from the same noise across temporal groups.
Group-specific hidden states still condition different velocity fields, allowing changes over time.

\paragraph{Time-aware semantic attention.}
\label{sec:time_rope}
\label{sec:render_order}

Coupled sampling coordinates the random inputs across groups. The synthesizer also needs to associate each group with its intended video time. Semantic tokens can encode temporal cues, and their grouping specifies when they occur in the sequence. Once the synthesizer flattens the groups into cross-attention keys and values, it must infer timing from feature content unless it receives explicit temporal positions.
\textbf{Without temporal positions, list order is invisible to cross-attention.}
For query, key and value matrices $Q$, $K$ and $V$, and a permutation matrix $P$,
\begin{equation}
\operatorname{Attn}(Q,PK,PV)
=\operatorname{Attn}(Q,K,V).
\label{eq:permutation}
\end{equation}
We evaluate this spatial sensitivity further in \cref{sec:supp_probes}.

As illustrated in \cref{fig:method_story}(c), \emph{semantic time RoPE} assigns groups to video times by applying the synthesizer's temporal rotary embedding~\cite{su2024roformer} to video queries and semantic keys.
Let $q$, $k_{\mathrm{text}}$ and $k_{\mathrm{sem}}$ be projected head vectors of dimension $d$.
For a query at VAE latent-frame index $t$ and a semantic token at time $\tau_g$, $R_t$ and $R_{\tau_g}$ rotate only the temporal subspace.
We use the logits
\begin{equation}
\begin{aligned}
\ell_{\mathrm{text}}&=q^\top k_{\mathrm{text}}/\sqrt d,\\
\ell_{\mathrm{sem}}&=(R_tq)^\top R_{\tau_g}k_{\mathrm{sem}}/\sqrt d.
\end{aligned}
\label{eq:time_logits}
\end{equation}
The semantic logit now depends on the relative time offset $\tau_g-t$.
Text logits and all values remain unchanged, and one joint softmax normalizes over text and semantic keys (detailed in \cref{sec:supp_time_attention}).
We assign group times from sampled frame-pair centers in latent-frame coordinates.

Comparing videos synthesized from the same semantic sequence in the correct order versus with two groups swapped (\cref{fig:probes}(c) in \cref{sec:supp_probes}), the PSNR advantage of the correct order increases from 0.01 to 0.51\,dB with temporal positions in a controlled study.
This probe supports sensitivity to content--time assignments, while task-level ordering and consistency are evaluated at 480p in \cref{sec:experiments}.

\takeawaybox{\textbf{Takeaway 3.} Shared noise couples successive semantic groups during sampling, and explicit time positions tell the synthesizer when each group belongs.}

\subsection{Joint fine-tuning and reward post-training}
\label{sec:reward_posttraining}

\paragraph{End-to-end joint fine-tuning.}
After independent predictor and synthesizer adaptation at 121 frames (480p), we jointly fine-tune both modules end-to-end for 10k steps while keeping the vision encoder, codec, and T5 text encoder frozen (\cref{sec:supp_impl,tab:stages}).
At each step, the predictor samples semantic tokens via 8-step coupled Euler integration with truncated backpropagation through time (BPTT), retaining gradients on the final Euler step so video denoising gradients flow back through the semantic adapter into the predictor.
Mixing 50\% noisy oracle tokens, 30\% differentiable predicted tokens, and 20\% dropped tokens closes the module gap without hurting sharpness.

\paragraph{Reward-based post-training.}
To further align feature-space prediction with perceptual video quality, we post-train the semantic predictor with DiffusionNFT~\cite{zheng2025diffusionnft} on T2V rollouts while keeping the synthesizer fixed.
For each prompt $\cond$, a rollout predictor samples $K$ semantic sequences, the synthesizer renders a video $\video$ from each sequence, and we score each video with a weighted combination of CLIP prompt alignment, OCR text rendering, and aesthetic quality:
\begin{equation}
R(\video,\cond)=w_{\mathrm{clip}}R_{\mathrm{clip}}
+w_{\mathrm{ocr}}R_{\mathrm{ocr}}
+w_{\mathrm{aes}}R_{\mathrm{aes}},
\end{equation}
with nonnegative weights summing to one.
Rewards are centered per prompt and mapped to weights $r\in[0,1]$ shared across all temporal groups of a sequence, steering the predictor's velocity field toward high-reward trajectories and away from low-reward ones (details in \cref{sec:supp_rl}).
Although optimized on T2V rollouts, this reward-refined semantic predictor also transfers positively to instruction-guided V2V editing (\cref{sec:exp_quant}).

\section{Experiments}
\label{sec:experiments}

We evaluate \ours on text-to-video (T2V) generation and instruction-guided video-to-video (V2V) editing (\cref{sec:exp_quant}), followed by qualitative comparisons (\cref{sec:exp_qualitative}) and core ablations (\cref{sec:exp_analysis}). Additional ablations are provided in \cref{sec:supp_resolution,sec:supp_guidance,sec:supp_qual_ablation}.

\begin{table*}[t]
\centering
\caption{\textbf{Text-to-video generation on VBench and T2V-CompBench.}
Wan2.2-5B-FT controls for continued fine-tuning of the base synthesizer without semantic conditioning.
Best and second-best values per column are \textbf{bolded} and \underline{underlined}. Dashes indicate results that were not reported.}
\label{tab:t2v_reference}
\footnotesize
\setlength{\tabcolsep}{1.1pt}
\renewcommand{\arraystretch}{1.14}
\begin{tabularx}{\textwidth}{@{}>{\raggedright\arraybackslash}p{90pt}c*{10}{>{\centering\arraybackslash}X}@{}}
\toprule
& & \multicolumn{3}{c}{VBench (\%)~\cite{huang2024vbench}} & \multicolumn{7}{c}{T2V-CompBench (\%)~\cite{sun2025t2vcompbench}} \\
\cmidrule(lr){3-5}\cmidrule(lr){6-12}
Method & DiT
& \shortstack{Quality\\Score$\uparrow$}
& \shortstack{Overall\\consist.$\uparrow$}
& \shortstack{Semantic\\Score$\uparrow$}
& \shortstack{Consist.\\attr.$\uparrow$}
& \shortstack{Dynamic\\attr.$\uparrow$}
& \shortstack{Spatial\\rel.$\uparrow$}
& \shortstack{Motion\\binding$\uparrow$}
& \shortstack{Action\\binding$\uparrow$}
& Interact.$\uparrow$ & Numer.$\uparrow$ \\
\midrule
Wan2.2-TI2V~\cite{wan2025wan} & 5B & 82.79 & 22.41 & 77.01 & 80.50 & 17.50 & 62.61 & 24.49 & 71.33 & 75.50 & 45.28 \\
HunyuanVideo-1.5~\cite{wu2025hunyuanvideo15technicalreport} & 8.3B & \underline{85.09} & 26.44 & 75.82 & 64.91 & \textbf{25.05} & 64.42 & \underline{29.57} & 55.62 & 68.30 & \textbf{51.42} \\
UniVideo~\cite{wei2025univideo} & 13B & 80.41 & 22.62 & 74.21 & -- & -- & -- & -- & -- & -- & -- \\
OmniWeaving~\cite{pan2026omniweaving} & 8.3B & 84.37 & 22.46 & 78.03 & -- & -- & -- & -- & -- & -- & -- \\
VINO~\cite{chen2026vino} & 13B & 84.00 & 26.83 & 78.01 & -- & -- & -- & -- & -- & -- & -- \\
Bernini~\cite{bernini2026} & 14B & \textbf{85.18} & \underline{27.83} & \underline{82.49} & -- & -- & -- & -- & -- & -- & -- \\
\midrule
Wan2.2-5B-FT & 5B & 83.82 & 23.14 & 78.56 & 81.43 & 14.35 & 63.41 & 25.75 & 72.54 & 76.42 & 47.18 \\
\rowcolor{ourlight}
\textbf{\ours} & 5B & 84.02 & 26.87 & 81.83 & \underline{82.14} & 13.24 & \underline{65.52} & 26.43 & \underline{74.52} & \textbf{78.41} & \underline{50.58} \\
\rowcolor{ourlight}
\textbf{\ours + RL} & 5B & {84.57} & \textbf{27.93} & \textbf{82.83} & \textbf{82.76} & \underline{18.54} & \textbf{66.02} & \textbf{29.64} & \textbf{75.84} & \underline{78.24} & 50.03 \\
\bottomrule
\end{tabularx}
\end{table*}

\begin{table*}[t]
\centering
\caption{\textbf{Instruction-guided video editing on OpenVE-Bench.}
All our scores are evaluated on the full 431-example benchmark using Gemini 2.5 Pro (\texttt{06-17}).
Best and second-best values per column are \textbf{bolded} and \underline{underlined}.}
\label{tab:openve}
\small
\setlength{\tabcolsep}{2pt}
\renewcommand{\arraystretch}{1.14}
\begin{tabularx}{\textwidth}{@{}>{\raggedright\arraybackslash}p{98pt}c*{8}{>{\centering\arraybackslash}X}@{}}
\toprule
Method & DiT
& \shortstack{Global\\style$\uparrow$}
& \shortstack{Backgr.\\change$\uparrow$}
& \shortstack{Local\\change$\uparrow$}
& \shortstack{Local\\remove$\uparrow$}
& \shortstack{Local\\add$\uparrow$}
& \shortstack{Creative\\edit$\uparrow$}
& \shortstack{Subtitle\\edit$\uparrow$}
& Overall$\uparrow$ \\
\midrule
Ditto~\cite{bai2026ditto} & 14B & \underline{4.01} & 1.68 & 2.03 & 1.53 & 1.41 & 1.23 & 2.81 & 2.10 \\
Kiwi-Edit~\cite{kiwiedit} & 5B & 3.62 & 2.57 & 3.76 & \underline{3.36} & 2.57 & 3.08 & 2.91 & 3.12 \\
OpenVE-Edit~\cite{he2025openve-3m} & 5B & 3.16 & 2.36 & 2.98 & 1.85 & 2.15 & 2.31 & 2.91 & 2.53 \\
UniVideo~\cite{wei2025univideo} & 13B & 3.47 & 2.58 & 3.41 & 2.99 & \underline{2.83} & 3.07 & 2.87 & 3.05 \\
OmniWeaving~\cite{pan2026omniweaving} & 8.3B & 3.68 & 2.16 & \underline{3.78} & 2.68 & 1.83 & 2.80 & \underline{3.48} & 2.92 \\
VINO~\cite{chen2026vino} & 13B & 3.95 & 2.39 & 3.51 & 3.20 & 2.68 & 3.01 & 2.65 & 3.07 \\
Bernini~\cite{bernini2026} & 14B & \textbf{4.45} & \textbf{3.31} & \textbf{4.85} & \textbf{4.16} & \textbf{3.43} & \textbf{3.91} & \textbf{3.57} & \textbf{3.97} \\
\midrule
\rowcolor{ourlight}
\textbf{\ours} & 5B & 3.85 & 2.56 & 3.54 & 2.82 & 2.25 & 3.31 & 3.37 & 3.10 \\
\rowcolor{ourlight}
\textbf{\ours + RL} & 5B & 3.96 & \underline{2.88} & \underline{3.78} & 3.03 & 2.30 & \underline{3.42} & 3.47 & \underline{3.26} \\
\bottomrule
\end{tabularx}
\end{table*}

\subsection{Experimental setup}
\label{sec:setup}

\paragraph{Architecture and semantic interface.}
We instantiate the semantic predictor with Qwen3.5-4B~\cite{qwen3.5} and the video synthesizer with Wan2.2-TI2V-5B~\cite{wan2025wan}.
A per-token MLP codec (hidden width 1024) compresses each token to $d_z=512$ with fixed RMS normalization, and a mirrored decoder reconstructs 2560-d features for readback.
The predictor ingests compressed tokens via a linear input projector and samples each group with a 16-layer flow head.
In the synthesizer, a semantic adapter projects the tokens to cross-attention width, concatenating them with T5 embeddings across all cross-attention layers.
Full training datasets, multi-stage schedules, and optimization hyperparameters are detailed in \cref{sec:supp_impl} and \cref{tab:stages,tab:supp_datasets}.

\paragraph{Inference.}
The predictor integrates the flow head for 20 steps with guidance 2.0 and coupled noise ($\rho=1$), and the synthesizer denoises for 20 steps on T2V (30 steps on V2V) with text guidance $w_c=5$ and semantic guidance $w_z=1$. With the 4B MLLM, 16-layer flow head, and 5B DiT, \ours takes 230\,s per clip on one H20 GPU (vs.\ 205\,s for Wan2.2-5B).

\paragraph{Baselines and benchmarks.}
For T2V, we compare against task-specific generators~\cite{wan2025wan,wu2025hunyuanvideo15technicalreport} and unified multimodal systems~\cite{wei2025univideo,pan2026omniweaving,chen2026vino,bernini2026}.
To isolate the benefit of continuous semantic conditioning from extra video--text training, we include \emph{Wan2.2-5B-FT}, which fine-tunes the text-only synthesizer on the same data and update budget without a semantic branch.
For V2V editing, we compare against specialist editors~\cite{bai2026ditto, kiwiedit, he2025openve-3m} and the unified systems above.
We evaluate on VBench~\cite{huang2024vbench}, T2V-CompBench~\cite{sun2025t2vcompbench}, and OpenVE-Bench~\cite{he2025openve-3m}, scored by Gemini 2.5 Pro (\texttt{06-17}). Evaluation protocols and human evaluation details are provided in \cref{sec:supp_eval}. Reported model sizes refer to the video DiT;
Prax additionally uses a 4B MLLM and a flow head.

\begin{figure*}[t]
\centering
\resizebox{\textwidth}{!}{\includegraphics[width=\textwidth]{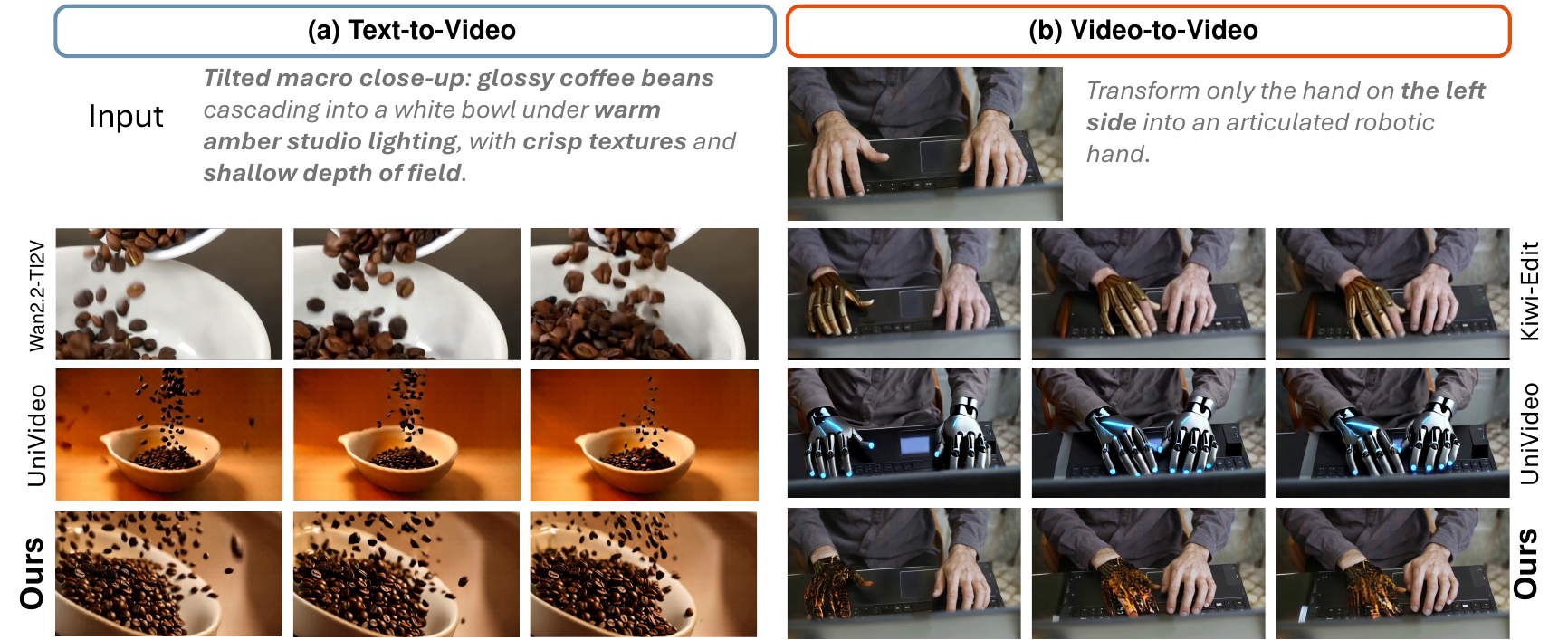}}
\caption{Qualitative comparisons on (a) text-to-video generation and (b) instruction-guided video editing.}
\label{fig:qualitative}
\end{figure*}

\subsection{Quantitative results}
\label{sec:exp_quant}
\label{sec:exp_main}

\paragraph{VBench.}
In \cref{tab:t2v_reference}, \ours improves over Wan2.2-TI2V across all metrics (+4.46 Overall Consistency, +4.82 Semantic Score) and beats the same-budget Wan2.2-5B-FT control (26.87 vs.\ 23.14 and 81.83 vs.\ 78.56), showing that the gains come from continuous semantic conditioning rather than extra fine-tuning.
With DiffusionNFT post-training, \ours + RL reaches 27.93 and 82.83, surpassing the 14B Bernini (27.83 / 82.49) using a 5B synthesizer.

\paragraph{T2V-CompBench.}
\ours outperforms Wan2.2 on six of seven compositional categories after SFT, and \ours + RL further improves to lead across all seven.
Despite a 5B backbone, \ours + RL beats the 8.3B HunyuanVideo-1.5 on five categories. This further demonstrates that continuous semantic planning with RL strengthens compositional generation on a compact 5B synthesizer.

\paragraph{OpenVE-Bench.}
In \cref{tab:openve}, \ours reaches 3.10 overall on V2V editing, outperforming OpenVE-Edit (2.53) and larger 8.3B--13B unified models (2.92--3.07). Even though DiffusionNFT post-training operates on T2V rollouts (\cref{sec:reward_posttraining}), the refined predictor transfers positively across all seven editing categories, lifting \ours + RL to 3.26 overall---second only to the 14B Bernini (3.97).
Remaining gaps on Local Remove (3.03) and Local Add (2.30) stem from the $352\times192$ semantic grid resolution (\cref{sec:supp_resolution}).

\paragraph{Human evaluation.}
Blind side-by-side preference studies (\cref{sec:supp_user_study,tab:supp_user_study}) corroborate these benchmark gains: evaluators prefer \ours + RL over Wan2.2-5B-FT (65.0\% vs.\ 22.0\% loss) and 8.3B HunyuanVideo-1.5 (57.5\% vs.\ 33.0\%) on T2V, and over Kiwi-Edit (44.5\% vs.\ 36.5\%) and 13B UniVideo (57.5\% vs.\ 35.5\%) on V2V.

\subsection{Qualitative results}
\label{sec:exp_qualitative}

\Cref{fig:qualitative} compares \ours with representative T2V and V2V baselines under matched inputs.
On T2V, \ours faithfully follows the compositional prompt's tilted macro framing, warm amber studio lighting, and crisp coffee-bean textures. Wan2.2-TI2V shows softer textures with weaker lighting and UniVideo misses the tilted close-up framing.
On V2V editing, \ours accurately restricts the robotic-hand transformation to the left hand with fine mechanical articulation and preserves the right hand, keyboard, and lighting. UniVideo over-applies the edit to both hands and alters the scene appearance, and Kiwi-Edit misses a finger.
\ours delivers stronger prompt grounding in generation and sharper spatial control in editing (more examples in \cref{sec:supp_qualitative}).

\subsection{Ablation and analysis}
\label{sec:exp_analysis}

\begin{table}[ht]
    \centering
    \caption{
        \textbf{Ablation of history-adaptive supervision (HAS)}. Subject denotes VBench Subject Consistency. All variants share the same training and inference settings, including TSA, and differ only in history and target construction.
    }
    \label{tab:has_ablation}
    \small
    \setlength{\tabcolsep}{4pt}
    \begin{tabular}{@{}lccc@{}}
        \toprule
        Training strategy
        & Quality$\uparrow$
        & Semantic$\uparrow$
        & Subject$\uparrow$ \\
        \midrule
        Teacher forcing
        & 73.45 & 63.74 & 91.17 \\
        Perturbed history + fixed target
        & 79.52 & 73.65 & 93.62 \\
        \textbf{HAS} (full model)
        & \textbf{84.02} & \textbf{81.83} & \textbf{98.51} \\
        \bottomrule
    \end{tabular}
\end{table}

\begin{table}[ht]
    \centering
    \caption{\textbf{Ablation of temporal semantic alignment (TSA).} All variants share the same settings, including HAS. Higher is better for Subject Consistency and Motion Smoothness; Dynamic Degree measures motion magnitude.}
    \label{tab:tsa_ablation}
    \small
    \setlength{\tabcolsep}{3pt}
    \renewcommand{\arraystretch}{1.08}
    \begin{tabularx}{\columnwidth}
        {@{}>{\raggedright\arraybackslash}p{0.43\columnwidth}YYY@{}}
        \toprule
        Variant
        & \shortstack{Subject\\Cons.$\uparrow$}
        & \shortstack{Motion\\Smooth.$\uparrow$}
        & \shortstack{Dynamic\\Degree} \\
        \midrule
        w/o coupled noise
        & 92.41 & 98.16 & 80.05 \\
        w/o temporal RoPE
        & 95.59 & 98.43 & 81.32 \\
        \textbf{TSA} (full model)
        & \textbf{98.51} & \textbf{99.37} & 81.24 \\
        \bottomrule
    \end{tabularx}
\end{table}

\paragraph{Effect of history-adaptive supervision.}
As shown in \cref{tab:has_ablation}, perturbed-history
training improves over standard teacher forcing, and
HAS yields further gains of 4.50, 8.18, and 4.89
in Quality, Semantic, and Subject Consistency scores.
This supports adapting targets to the conditioning
history rather than only perturbing the inputs.
Additional qualitative examples in the supplementary illustrate how HAS can preserve valid attribute
choices across predictions.

\paragraph{Effect of temporal semantic alignment.}
As shown in \cref{tab:tsa_ablation}, removing coupled
sampling or temporal RoPE reduces Subject Consistency
by 6.10 or 2.92 points, and lowers
Motion Smoothness.
The full model maintains similar Dynamic Degree,
indicating that the consistency gains do not substantially
reduce motion as measured by this metric.

\begin{table}[t]
\centering
\caption{Conditioning-interface and prompt-rewriting controls at 480p on VBench. Best values per column are \textbf{bolded}.}
\label{tab:interface_ablation}
\small
\setlength{\tabcolsep}{3.5pt}
\begin{tabular}{@{}lccc@{}}
\toprule
Conditioning interface & \shortstack{Quality\\Score$\uparrow$} & \shortstack{Overall\\consist.$\uparrow$} & \shortstack{Semantic\\Score$\uparrow$} \\
\midrule
Text-only & 83.82 & 23.14 & 78.56 \\
Rewrite (Qwen3.5$\to$T5) & 84.00 & 25.41 & 80.29 \\
MLLM hidden-state & 84.25 & 24.59 & 79.42 \\
\ours & 84.02 & \textbf{26.87} & 81.83 \\
Rewrite + \ours & \textbf{84.52} & 26.59 & \textbf{82.55} \\
\bottomrule
\end{tabular}
\end{table}

\paragraph{Conditioning interfaces and prompt rewriting.}
\Cref{tab:interface_ablation} compares five conditioning
configurations using the same 5B synthesizer and paired
sampling noise.
\emph{Rewrite} expands prompts with frozen
Qwen3.5~\cite{qwen3.5} before T5 encoding, while
\emph{MLLM hidden-state} supplies contextual hidden
states through an adapted connector.
\ours achieves higher Overall Consistency and Semantic
Score than either alternative, supporting explicit
visual prediction as an effective conditioning interface.
Combining rewritten text with semantic tokens (\emph{Rewrite + \ours})
further improves Quality from 84.02 to 84.52 and
Semantic Score from 81.83 to 82.55, suggesting that
prompt rewriting and continuous semantic conditioning
provide complementary benefits.
In \cref{sec:supp_bernini} (\cref{tab:supp_bernini_attn,tab:supp_bernini_causal,fig:supp_bernini_attn,fig:supp_bernini_visual}), we further audit cross-attention signal routing and inference-time causal control against Bernini's re-encoded interface: \ours maintains positive routing alignment ($\rho_{\mathrm{align}}=1.13\times\text{--}1.16\times$) and strong causal steering ($+20.00$ CLIP-T margin), whereas re-encoded pathways suffer value collapse or routing avoidance.

\section{Conclusion}
\label{sec:conclusion}

We presented \ours, connecting an MLLM to a video diffusion transformer through directly predicted continuous visual tokens, eliminating discrete quantization bottlenecks and extra MLLM re-encoding passes.
Our central finding is that oracle fidelity does not guarantee predictive utility: a representation must be selected for how well it synthesizes after autoregressive prediction.
Combining a compact bottleneck with HAS for rollout supervision, TSA for temporal coherence, end-to-end joint fine-tuning, and reward post-training on rendered videos yields consistent gains over matched-backbone controls (including prompt rewriting and hidden-state conditioning).
With a 5B synthesizer, \ours reaches 82.83 Semantic Score and 27.93 Overall Consistency on VBench, beats its 5B base on T2V-CompBench, and achieves 3.26 on OpenVE-Bench.
Remaining limitations include the spatial precision of our $352\times192$ semantic grid for small-object local edits and exact numeracy, as well as global camera-motion edits and longer video horizons (\cref{sec:supp_limitations}).

{
    \small
    \bibliographystyle{ieeenat_fullname}
    \bibliography{main}
}

\clearpage
\appendix
\newpage
\twocolumn[{%
  \centering
  \Large
  \textbf{\thetitle}\\
  \vspace{0.5em}Supplementary Material \\
  \vspace{0.9em}
  \begin{tikzpicture}
    \node[
      fill=panelgray,
      draw=ourblue!35,
      line width=0.6pt,
      rounded corners=3pt,
      inner xsep=11pt,
      inner ysep=8pt,
      text width=\dimexpr\textwidth-23pt\relax,
      align=left,
      path picture={%
        \fill[ourblue] (path picture bounding box.north west)
          rectangle ([xshift=3pt]path picture bounding box.south west);
      }
    ] (suppbox) {%
      \noindent
      \makebox[\linewidth]{%
        {\small\textbf{\color{ourdark}Supplementary Material Overview}}%
        \hfill{\scriptsize\color{mutedgray}Clickable section and figure/table links}%
      }%
      \par\vspace{3.5pt}%
      {\color{ourblue!35}\hrule height 0.5pt}%
      \par\vspace{5.5pt}%
      \footnotesize\color{inkgray}%
      \begin{tabular*}{\linewidth}{@{\extracolsep{\fill}}>{\raggedright\arraybackslash}p{0.485\linewidth}>{\raggedright\arraybackslash}p{0.485\linewidth}@{}}
        {\color{ourdark}\bfseries \Cref{sec:supp_related_work}: Additional Related Work} &
        {\color{ourdark}\bfseries \Cref{sec:supp_probes}: Diagnostic Probes \& Analysis} \\[1.5pt]
        \textbullet~Extended interface taxonomy (\cref{fig:interfaces}) &
        \textbullet~Direct vs.\ re-encoded plans (\cref{sec:supp_bernini}, \cref{fig:supp_bernini_attn,fig:supp_bernini_visual}) \\[1.5pt]
        \textbullet~Broader semantic planning \& sampling context &
        \textbullet~Validation loss vs.\ video quality (\cref{sec:supp_loss}, \cref{fig:loss}) \\[5pt]
        {\color{ourdark}\bfseries \Cref{sec:supp_impl}: Implementation \& Post-Training} &
        \textbullet~Association \& temporal probes (\cref{sec:supp_association,sec:supp_temporal_probes}, \cref{fig:probes}) \\[1.5pt]
        \textbullet~Architecture, data (\cref{tab:supp_datasets}) \& stages (\cref{tab:stages}) &
        \textbullet~480p grid resolution (\cref{sec:supp_resolution}, \cref{tab:supp_resolution}) \\[1.5pt]
        \textbullet~Temporal semantic attention (\cref{sec:supp_time_attention}) &
        \textbullet~Semantic guidance scale ablation (\cref{sec:supp_guidance}) \\[5pt]
        \textbullet~DiffusionNFT reward post-training (\cref{sec:supp_rl}) &
        {\color{ourdark}\bfseries \Cref{sec:supp_qualitative}: Qualitative Results \& Limitations} \\[1.5pt]
        {\color{ourdark}\bfseries \Cref{sec:supp_eval}: Evaluation \& Human Study} &
        \textbullet~T2V comparisons (\cref{sec:supp_qual_t2v}, \cref{fig:supp_t2v,fig:supp_t2v_bench}) \\[1.5pt]
        \textbullet~VBench, CompBench, OpenVE \& FVD (\cref{sec:supp_compbench}) &
        \textbullet~V2V editing (\cref{sec:supp_qual_v2v}, \cref{fig:supp_v2v,fig:supp_v2v_local}) \\[1.5pt]
        \textbullet~Human evaluation (\cref{sec:supp_user_study}, \cref{tab:supp_user_study}) &
        \textbullet~HAS \& TSA visual ablations (\cref{sec:supp_qual_ablation}, \cref{fig:supp_ablations}) \\[1.5pt]
        & \textbullet~Failure cases, limitations \& impact (\cref{sec:supp_limitations}, \cref{fig:supp_failure_cases})
      \end{tabular*}
      \par\vspace{5pt}%
      {\color{ourblue!35}\hrule height 0.5pt}%
      \par\vspace{4pt}%
      {\footnotesize\color{inkgray}\noindent{\color{ourdark}\bfseries Accompanying Video:}\;
      Animated side-by-side T2V/V2V comparisons, 480p HAS \& TSA ablations, and causal perturbation demos are available on our \href{https://multimedia-semantic-analytics-lab.github.io/Prax/}{project page}.\par}
    };
  \end{tikzpicture}
  \vspace{0.9em}
}]

\section{Additional Related Work}
\label[appendix]{sec:supp_related_work}

\begin{figure}[t]
\centering
\includegraphics[width=\columnwidth]{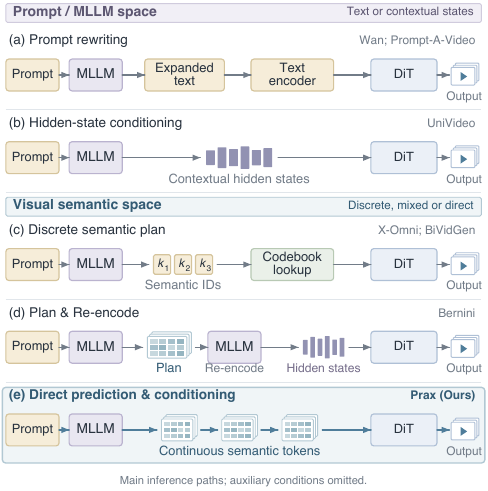}
\caption{\textbf{Interfaces for guiding generation.}
(a--b) Prompt / MLLM space. (c--e) Visual semantic space.
Bernini~\cite{bernini2026} re-encodes its plan; \ours consumes predicted semantic tokens directly.}
\label{fig:interfaces}
\end{figure}

\Cref{sec:related_work} compares discrete and continuous semantic planning.
This section covers broader conditioning interfaces, latent representations, and sequence-modeling methods.
\Cref{fig:interfaces} summarizes the extended interface taxonomy.

\paragraph{LLM conditioning via text or hidden states.}
Prompt rewriting transfers LLM interpretation through natural language, as in Wan~\cite{wan2025wan} and Prompt-A-Video~\cite{ji2024promptavideo}.
Hidden-state interfaces instead pass contextual representations to the generator.
ELLA~\cite{hu2024ella} adapts LLM features for image diffusion, MetaQueries~\cite{pan2025metaquery} extracts conditioning tokens with learnable queries, and UniVideo~\cite{wei2025univideo} maps MLLM hidden states to a video diffusion backbone through a learned connector.
These interfaces do not require the LLM to predict explicit visual features.
In contrast, \ours directly feeds predicted continuous visual tokens to the synthesizer.

\paragraph{Semantic representations for generation.}
Pretrained visual features guide generative models in several ways.
REPA~\cite{yu2025repa} aligns diffusion hidden states with visual-encoder features, and REPA-E~\cite{leng2025repae} extends this alignment to jointly tune the VAE and diffusion model.
RAE~\cite{zheng2025rae} defines the generative latent space with a pretrained representation encoder and a learned decoder.
For video, SemanticGen~\cite{bai2025semanticgen} generates compressed semantic features with one diffusion model and synthesizes VAE latents with a second.
We build on semantic compression, predict these features autoregressively with an MLLM, and align their temporal structure with the synthesizer.

\paragraph{Text- and image-to-video diffusion.}
CogVideoX~\cite{yang2025cogvideox}, HunyuanVideo~\cite{kong2024hunyuanvideo}, and Wan~\cite{wan2025wan} synthesize videos with text-conditioned latent diffusion transformers.
Compositional alignment remains difficult~\cite{sun2025t2vcompbench}, and VBench~\cite{huang2024vbench} and VBench-2.0~\cite{zheng2025vbench2} evaluate broader visual quality and semantic consistency.
Image-to-video models condition on an initial frame, which can suppress motion through conditional image leakage~\cite{zhao2024conditional}.
Our ablations keep the synthesizer fixed to isolate the effect of semantic conditioning.

\paragraph{Latent-space design.}
VA-VAE~\cite{yao2025vavae} shows that reconstruction fidelity alone does not determine generation quality.
VuGen~\cite{chen2025vugen} and UniCom~\cite{zhao2026unicom} analyze the difficulty of modeling high-dimensional semantic features, and VIV~\cite{zhong2026viv} measures diffusability via irreducible velocity variance.
HART~\cite{tang2025hart}, Semanticist~\cite{wen2025semanticist}, and TexTok~\cite{zha2025textok} structure visual tokens via quantization, variance-ordered spectra, or text conditioning.
Our oracle--prediction comparison directly separates the information present in a visual space from what an MLLM can predict from text.

\paragraph{Exposure bias in continuous autoregressive generation.}
MAR~\cite{li2024mar}, NOVA~\cite{deng2025nova}, VideoMAR~\cite{yu2025videomar}, and UniFluid~\cite{fan2025unifluid} predict continuous visual tokens with diffusion or flow heads.
Teacher forcing conditions on ground-truth histories, creating a train--test mismatch against generated histories.
Prior work addresses this gap through scheduled sampling~\cite{bengio2015scheduled}, noise-perturbed histories in Diffusion Forcing~\cite{chen2024diffusionforcing}, DFoT~\cite{song2025dfot}, and RAE-AR~\cite{yu2026raear}, rollout training in Self Forcing~\cite{huang2025selfforcing}, and parallel resampling in PRA~\cite{xu2026pra}.
These methods perturb the history but keep the supervision target fixed.
HAS instead shifts the next target by the preceding group's residual to preserve valid trajectory divergence.

\section{Implementation, Training, and Post-Training Details}
\label[appendix]{sec:supp_impl}

\subsection{Architecture, Data, and Training Stages}

\paragraph{Duration-agnostic semantic token extraction.}
For any $T$-frame clip at 24\,fps matching the VAE temporal stride ($T = 4k+1$, e.g., $T=33$ for 1.4\,s pretraining and $T=121$ for 5.0\,s fine-tuning), we sample three frame pairs at normalized positions $(0,0)$, $(\tfrac{1}{4},\tfrac{1}{2})$, and $(\tfrac{3}{4},1)$ of the clip span $T-1$:
\begin{equation}
  (0,0),\quad
  \Big(\tfrac{T-1}{4},\,\tfrac{T-1}{2}\Big),\quad
  \Big(\tfrac{3(T-1)}{4},\,T-1\Big),
  \label{eq:frame_sampling}
\end{equation}
yielding $(0,0),(8,16),(24,32)$ at $T=33$ and $(0,0),(30,60),(90,120)$ at $T=121$ (with rounding for arbitrary $T$).
Because Qwen3.5's vision encoder merges each pair along time, this layout always produces $G=3$ temporal groups with a fixed semantic token count independent of clip duration $T$.
Repeating frame $0$ in the first group aligns video encoding with the single-image path, enabling seamless sharing across T2I, I2V, and T2V.
For editing tasks, source semantic tokens are injected token-wise into the predictor via a zero-initialized linear projection.

\paragraph{Codec.}
The feature encoder is a per-token MLP (2560$\to$512, hidden width 1024) followed by fixed per-token RMS normalization, paired with a mirrored decoder that reconstructs 2560-d features for supervision.
We train the codec and semantic adapter (LR $10^{-4}$, 500-step linear warmup) for 4k steps using Huber + cosine feature reconstruction loss ($\mathcal{L}_{\mathrm{Huber}} + 0.1(1-\cos)$) alongside the denoising loss of the frozen pretrained synthesizer through the semantic adapter (\cref{fig:pipeline}(c)).
The trained semantic adapter initializes Stage~1 synthesizer adaptation, while the feature encoder stays frozen throughout all subsequent stages, preventing latent collapse while feeding 512-d tokens to the synthesizer.

\paragraph{Predictor.}
The semantic predictor pairs Qwen3.5-4B~\cite{qwen3.5} with a 16-layer flow-matching head (width 3072) operating on 512-d tokens, trained with standard logit-normal timesteps ($u\sim\mathcal{N}(0,1)$, $t=\sigma(u)$, unit shift, 4 timesteps per token).
Base supervised fine-tuning (SFT) stages add Gaussian context noise ($\sigma=0.2$) and apply 10\% condition dropout (5\% text-only, 5\% full-condition) during multi-task training to enable classifier-free guidance (CFG).
The 480p multi-task stage enables HAS ($\lambda=1$) via partial resampling: we independently select 50\% of context tokens (per-token i.i.d.\ Bernoulli), run 8-step parallel unguided Euler resampling from $t_0\sim\mathcal{U}(0,1)$ conditioned on a single reference MLLM forward pass, and apply stop-gradient to both the resampled history $\hat{\plan}_{<g}$ and transferred residual $\bm\delta_{g-1}$.
At inference, the head uses a 20-step first-order Euler ODE solver (unit shift, empty-prompt unconditional branch) with CFG $2.0$ and coupled noise ($\rho=1$ in base SFT and editing; relaxed to $\rho\in[0,0.3]$ for T2V after 121-frame joint training to balance temporal consistency and large-scale motion).

\paragraph{Synthesizer.}
We adapt Wan2.2-TI2V-5B~\cite{wan2025wan} with semantic dropout (0.15 in base SFT), semantic noise $\mathcal{U}(0,0.3)\times\mathrm{RMS}$, and logit-normal flow matching with token-count-dependent dynamic flow shift $\alpha(N)=\mathrm{clip}(1.0+0.65\log_2(N/256),1,8)$ ($\alpha\approx 4.62$ for 121-frame $832\times480$ clips).
Semantic time RoPE operates on Wan's temporal 3D RoPE subspace (the first 44 dimensions per head).
Under the VAE's $4\times$ temporal compression, a $T$-frame clip maps to $L = 1 + (T-1)/4$ latent frames ($0,\dots,L-1$).
Each sampled pixel frame $t$ maps to latent index $\ell(t) = \lceil t/4 \rceil$, and group $g$ is anchored at the midpoint of its pair's latent coordinates,
\begin{equation}
  \tau_g = \Big\lceil \tfrac{1}{2}\big(\ell(t_{g,1}) + \ell(t_{g,2})\big) \Big\rceil,
  \label{eq:latent_time}
\end{equation}
which places the three groups near $(0,\tfrac{3}{8},\tfrac{7}{8})(L-1)$, specifically at $(0,3,7)$ for $T=33$ ($L=9$) and $(0,12,27)$ for $T=121$ ($L=31$).
Single images and dropped semantic tokens use $\tau=0$.
For source-conditioned tasks, image editing and I2V inject the source image as reference tokens.
V2V editing instead injects source latents via a zero-initialized 3D source patch embedding added element-wise at constant scale, avoiding sequence-length doubling on 121-frame clips.
Inference uses a 2nd-order UniPC multistep solver with the same dynamic flow shift (20 steps for T2V; 30 steps for V2V editing), text guidance $w_c=5$, semantic guidance $w_z=1$, and Wan2.2's default negative prompt for the unconditional branch.

\paragraph{Training data.}
Pretraining uses 33-frame 24\,fps clips from Koala-36M~\cite{wang2025koala36m} ($\sim$35M clips), OpenVid-1M~\cite{nan2025openvid} ($\sim$1M clips for the synthesizer; a 4k subset for the codec and predictor), and $\sim$6.4M internal images, with 0.5k disjoint OpenVid clips held out for validation and diagnostic probes.
Unified multi-task training mixes five streams with base task weights $1.0:1.0:1.0:1.5:1.5$ (\cref{tab:supp_datasets}): T2I, T2V, frame-conditioned continuation (I2V), image editing ($\sim$6.6M pairs across eight datasets), and video editing ($\sim$2.9M triplets from Kiwi-Edit~\cite{kiwiedit}, plus 742k OpenVE-3M~\cite{he2025openve-3m} subtitle/removal pairs during 121-frame adaptation).
For 121-frame fine-tuning (5.0\,s at 24\,fps, $832\times480$, keeping native $4k+1$ durations for shorter clips), we enable paired temporal alignment on V2V triplets with mismatched lengths or frame rates to prevent source--target drift, using task weights $0.4:1.0:1.0:0.6:1.5$ for independent 121-frame adaptation and $0.2:2.0:0.8:0.3:1.5$ during joint fine-tuning to strengthen 5\,s T2V motion.

\begin{table}[t]
\centering
\caption{\textbf{Multi-task training dataset mixture.}
Task weights, approximate sample counts, and intra-task sampling weights used in multi-task training.}
\label{tab:supp_datasets}
\scriptsize
\setlength{\tabcolsep}{2.5pt}
\begin{tabular*}{\columnwidth}{@{\extracolsep{\fill}}llrr@{}}
\toprule
Task (weight) & Dataset & Samples & Weight \\
\midrule
T2I (1.0) & Internal image data & 6.4M & 1.000 \\
\midrule
\multirow{2}{*}{T2V (1.0)} & Koala-36M~\cite{wang2025koala36m} & 35M & 0.950 \\
 & OpenVid-1M subset~\cite{nan2025openvid} & 4k & 0.050 \\
\midrule
\multirow{2}{*}{Frame-cond.\ (1.0)} & Koala-36M~\cite{wang2025koala36m} & 35M & 0.950 \\
 & OpenVid-1M subset~\cite{nan2025openvid} & 4k & 0.050 \\
\midrule
\multirow{8}{*}{Image edit (1.5)} & CrispEdit-2M~\cite{chow2025editmgt} & 2.3M & 0.700 \\
 & OmniGen2-Edit~\cite{wu2026omnigen2} & 1.7M & 0.500 \\
 & GPT-Image-Edit-1.5M~\cite{wang2025gptimageedit} & 1.5M & 0.300 \\
 & NHR-Edit~\cite{kuprashevich2025nhredit} & 720k & 0.250 \\
 & Pico-Banana~\cite{qian2025picobanana} & 260k & 0.200 \\
 & SEED-Edit (Part 2)~\cite{ge2024seeddataedit} & 50k & 0.125 \\
 & SEED-Edit (Part 3)~\cite{ge2024seeddataedit} & 80k & 0.125 \\
 & ShareGPT-4o-Image~\cite{chen2025sharegpt4oimage} & 46k & 0.100 \\
\midrule
Video edit (1.5) & Kiwi-Edit~\cite{kiwiedit} & 2.9M & 1.000 \\
\bottomrule
\end{tabular*}
\end{table}

\paragraph{Optimization and training stages.}
All stages use AdamW ($\beta=(0.9,0.95)$, zero weight decay), bf16 mixed precision, DeepSpeed ZeRO-2, gradient checkpointing, and gradient norm clipping at 1.0.
Training proceeds in four stages (\cref{tab:stages}):
\begin{enumerate*}[label=(\roman*)]
\item \textbf{Stage 1 (Codec \& Synthesizer, 33-frame):} we first train the feature codec for 4k steps against the frozen synthesizer, then train the synthesizer and semantic adapter (LR $2\times10^{-5}$, 100-step warmup, with three-group semantic layout and semantic time RoPE enabled by default) at 256p for 10k steps followed by 480p ($832\times480$) for 3k steps.
\item \textbf{Stage 2 (Predictor, 33-frame):} with the codec frozen, we train the semantic predictor (LR $10^{-5}$ for the language model, $10^{-4}$ for the flow head and projectors) first on 256p T2V clips (10k steps) and then on 480p multi-task data with HAS enabled (15k steps).
\item \textbf{Stage 3 (121-frame Quality \& Joint Fine-Tuning, 480p):} we extend both modules to 121-frame multi-task clips under \cref{eq:frame_sampling,eq:latent_time} (20k steps for the synthesizer; 30k steps for the predictor), followed by 10k steps of end-to-end joint predictor--synthesizer fine-tuning.
\item \textbf{Stage 4 (Reward Post-Training):} we run 3k steps of DiffusionNFT RL on the predictor with the synthesizer frozen (\cref{sec:supp_rl}).
\end{enumerate*}

\paragraph{End-to-end joint predictor--synthesizer training.}
To close the train--inference gap between independently trained modules and improve 5-second motion, Stage~3 jointly trains the semantic predictor (LM, flow head, and source-alignment projection) and the video synthesizer (DiT, semantic adapter, and source patch embedding) for 10k steps.
The vision encoder, feature codec, and text encoder (UMT5-XXL, denoted T5 throughout) remain frozen.
At each step, the predictor's flow head runs 8-step Euler sampling from coupled noise with truncated backpropagation through time (BPTT): steps 0--6 run without gradients, and step 7 retains the computation graph to pass differentiable predicted semantic tokens directly into the semantic adapter.
Video denoising gradients thus backpropagate into the predictor.
To maintain visual sharpness alongside predicted-token adaptation, the synthesizer receives a three-way mix of 50\% noisy oracle tokens, 30\% 8-step differentiable predicted tokens, and 20\% dropped tokens.
Text dropout ($0.08$) applies only to the predictor prompt, with zero T5 dropout on the synthesizer.
Differential learning rates are $3\times10^{-6}$ for the synthesizer DiT, $1.5\times10^{-5}$ for the semantic adapter, $5\times10^{-6}$ for the predictor LM, and $2\times10^{-5}$ for the flow head and source projection.

\begin{table}[t]
\centering
\caption{\textbf{Four-stage training pipeline.}
Stage~1 trains the codec and synthesizer (with semantic time RoPE enabled by default);
Stage~2 trains the semantic predictor;
Stage~3 scales both modules to 121-frame clips and fine-tunes them jointly;
Stage~4 applies DiffusionNFT post-training (\cref{sec:supp_rl}).}
\label{tab:stages}
\scriptsize
\setlength{\tabcolsep}{2.5pt}
\begin{tabular*}{\columnwidth}{@{\extracolsep{\fill}}lllr@{}}
\toprule
Stage & Trained & Setting & Steps \\
\midrule
\multicolumn{4}{@{}l}{\textit{Stage 1: Codec \& Video Synthesizer (33f)}} \\
Codec & codec, adapter & 2560$\to$512 (frozen DiT) & 4k \\
Synthesizer (256p) & DiT, adapter & 256p, 3-group + RoPE & 10k \\
Synthesizer (480p) & DiT, adapter & 480p ($832\times480$) & 3k \\
\midrule
\multicolumn{4}{@{}l}{\textit{Stage 2: Semantic Predictor (33f)}} \\
Predictor (T2V) & LM, head & 256p, T2V only & 10k \\
Predictor (multi-task) & LM, head & 480p, multi-task + HAS & 15k \\
\midrule
\multicolumn{4}{@{}l}{\textit{Stage 3: 121-Frame Quality \& Joint Fine-Tuning (480p)}} \\
Synthesizer (121f) & DiT, adapter & 121f, multi-task & 20k \\
Predictor (121f) & LM, head & 121f, multi-task & 30k \\
Joint fine-tuning & Pred., Synth. & 121f, end-to-end BPTT & 10k \\
\midrule
\multicolumn{4}{@{}l}{\textit{Stage 4: Reward Post-Training (480p)}} \\
DiffusionNFT RL & LM, head & $K=4$ rollouts, frozen DiT & 3k \\
\bottomrule
\end{tabular*}
\end{table}

\subsection{Temporal Semantic-Attention Implementation}
\label[appendix]{sec:supp_time_attention}

We compute the logits in \cref{eq:time_logits} with a single joint softmax over text and semantic keys.
Given projected head vectors of dimension $d$, we form
\begin{equation}
\begin{aligned}
q'&=[q,R_tq],\\
k'_{\mathrm{text}}&=[k_{\mathrm{text}},\bm0],\\
k'_{\mathrm{sem}}&=[\bm0,R_{\tau_g}k_{\mathrm{sem}}].
\end{aligned}
\label{eq:joint_attention}
\end{equation}
Their inner products yield the unrotated text logits and temporally rotated semantic logits.
Values remain unchanged, and all keys share one softmax normalization.
We keep the attention scale at $d^{-1/2}$ rather than $(2d)^{-1/2}$ so that text and semantic logits keep their original scale.
When all timestamps equal zero, this construction reduces exactly to standard joint text and semantic attention.

\subsection{Reward-Based Post-Training (DiffusionNFT)}
\label[appendix]{sec:supp_rl}

\Cref{sec:reward_posttraining} post-trains the semantic predictor with DiffusionNFT~\cite{zheng2025diffusionnft} with the synthesizer frozen.
For a sampled group $\plan_g$, we construct the noisy input $\plan_g^{(t)}$ via \cref{eq:fm} and define the flow target $u_g=\plan_g-\bm\epsilon$.
Let $v_{\mathrm{old}}$ and $v_\theta$ denote the rollout and trainable velocity fields evaluated at $(\plan_g^{(t)},t\mid\plan_{<g},\cond)$ on the sampled history $\plan_{<g}$.
DiffusionNFT defines two implicit velocity fields:
\begin{equation}
v_\theta^\pm=v_{\mathrm{old}}\pm\beta(v_\theta-v_{\mathrm{old}}),
\end{equation}
where $\beta$ controls update strength (following the default DiffusionNFT configuration, $\beta=1.0$).
The reward-weighted flow objective is
\begin{equation}
\mathcal L_{\mathrm{NFT}}=
\mathbb E\!\left[
r\|v_\theta^+-u_g\|_2^2+
(1-r)\|v_\theta^--u_g\|_2^2
\right],
\label{eq:nft}
\end{equation}
averaged over sampled sequences, groups, flow times, and noise.
For each prompt $\cond$, we roll out $K=4$ semantic sequences with $v_{\mathrm{old}}$, render 480p clips with the frozen synthesizer, and evaluate CLIP prompt alignment, aesthetic quality, and OCR text rendering.
Each individual reward is first normalized to $(0,1)$ and combined with weights $w_{\mathrm{clip}}=0.50$, $w_{\mathrm{aes}}=0.35$, and $w_{\mathrm{ocr}}=0.15$, then group-centered across the $K=4$ rollouts per prompt to yield optimality weights $r\in[0,1]$.
High rewards emphasize the positive field to pull $v_\theta$ toward strong rollouts; low rewards emphasize the negative field to push updates away from weak ones.
We train the predictor (LM and flow head) under \cref{eq:nft} for 3k steps with the synthesizer frozen.

\section{Evaluation Protocols and Human Study}
\label[appendix]{sec:supp_eval}

\subsection{Benchmark and Statistical Protocols}
\label[appendix]{sec:supp_compbench}

\paragraph{VBench.}
We evaluate on all prompts covering the VBench dimensions in \cref{tab:t2v_reference,tab:has_ablation,tab:tsa_ablation,tab:interface_ablation}, using VBench's GPT-extended long prompts (101 words on average vs.\ 8 for short prompts).
Following the extended-prompt protocol, we generate videos from long prompts and score them against the corresponding short prompts.
We report Quality Score, Overall Consistency, and Semantic Score, scoring each prompt only on its assigned dimensions.
Main benchmarks use 121-frame (5.0\,s, 24\,fps) $832\times480$ clips, and controlled ablations use matched settings.

\paragraph{T2V-CompBench.}
We evaluate all 200 prompts per category (1,400 prompts across seven compositional dimensions) under one unified evaluator configuration.
The motion-binding evaluator sorts foreground masks by object index to eliminate file-system ordering effects on two-object prompts.
Temporal sampling extracts 8 uniformly spaced frames per 121-frame, 24\,fps clip.

\paragraph{OpenVE-Bench.}
We evaluate all 431 examples across the seven non-camera editing categories of OpenVE-Bench~\cite{he2025openve-3m} (Global Style, Background Change, Local Change, Local Remove, Local Add, Creative Edit, and Subtitle Edit).
Edited videos are synthesized at 480p matching the source aspect ratio (e.g., $864\times480$ for 16:9 source clips; 121 frames, 30 UniPC steps) and scored on a 1--5 scale using the official Gemini 2.5 Pro (\texttt{06-17}) evaluator.

\paragraph{FVD and paired bootstrap.}
In \cref{fig:analysis_fvd}, FVD compares 500 generated clips and 500 held-out real clips against a disjoint reference set.
For paired diagnostic comparisons, we run 10{,}000 prompt-level bootstrap resamples (keeping all seeds of each prompt together) and report percentile 95\% confidence intervals; throughout the supplementary, $\sig$ marks differences whose 95\% confidence interval excludes zero.
Paired conditions share prompts and synthesizer noise.

\subsection{Human Evaluation}
\label[appendix]{sec:supp_user_study}

\paragraph{Setup and protocol.}
We conduct blind side-by-side human preference studies using a holistic Good / Same / Bad (Win / Tie / Loss) protocol to verify whether automated benchmark gains reflect human perception.
For T2V generation, we randomly sample 40 compositional prompts from VBench and T2V-CompBench and compare \ours + RL against Wan2.2-5B-FT and HunyuanVideo-1.5.
For V2V editing, we sample 35 clips from OpenVE-Bench (5 per editing category) and compare \ours + RL against Kiwi-Edit and UniVideo.
All video pairs are anonymized and displayed in randomized left--right order alongside the prompt, plus the source clip for V2V.
We recruit 15 independent evaluators.
Each pair receives 5 independent ratings (50 pairs per evaluator), yielding 400 pairwise judgments for T2V and 350 for V2V.

\paragraph{Evaluation criterion.}
For each pair, evaluators cast one overall preference vote (\emph{Win}, \emph{Tie}, or \emph{Loss} for \ours + RL).
On T2V, evaluators judge overall quality jointly across prompt alignment, temporal consistency, and visual fidelity.
On V2V, they judge overall editing quality jointly across instruction following, preservation of unedited regions, and visual stability.

\paragraph{Results.}
\Cref{tab:supp_user_study} reports the overall Win / Tie / Loss rates.
On T2V, evaluators prefer \ours + RL over both Wan2.2-5B-FT (65.0\% win vs.\ 22.0\% loss) and the 8.3B HunyuanVideo-1.5 (57.5\% win vs.\ 33.0\% loss).
On V2V, evaluators prefer \ours + RL over both Kiwi-Edit (44.5\% win vs.\ 36.5\% loss) and the 13B UniVideo (57.5\% win vs.\ 35.5\% loss).

\begin{table}[t]
\centering
\caption{\textbf{Human preference study (Good / Same / Bad).}
Overall pairwise Win / Tie / Loss (\%) of \ours + RL against each baseline across 400 T2V and 350 V2V blind evaluations (15 evaluators, 5 ratings per pair).}
\label{tab:supp_user_study}
\small
\setlength{\tabcolsep}{4pt}
\renewcommand{\arraystretch}{1.12}
\begin{tabular*}{\columnwidth}{@{\extracolsep{\fill}}lccc@{}}
\toprule
Comparison (\ours + RL vs.) & Win (\%) & Tie (\%) & Loss (\%) \\
\midrule
\multicolumn{4}{@{}l}{\textit{(a) Text-to-Video Generation (40 prompts)}} \\
Wan2.2-5B-FT & 65.0 & 13.0 & 22.0 \\
HunyuanVideo-1.5 & 57.5 & 9.5 & 33.0 \\
\midrule
\multicolumn{4}{@{}l}{\textit{(b) Video-to-Video Editing (35 clips)}} \\
Kiwi-Edit & 44.5 & 19.0 & 36.5 \\
UniVideo & 57.5 & 7.0 & 35.5 \\
\bottomrule
\end{tabular*}
\end{table}

\section{Diagnostic Probes and Method Analysis}
\label[appendix]{sec:supp_probes}

\subsection{Direct vs.\ Re-Encoded Semantic Plans: \ours vs.\ Bernini}
\label[appendix]{sec:supp_bernini}

Among unified video models, Bernini~\cite{bernini2026} is closest to \ours: both predict continuous visual semantics prior to diffusion synthesis.
Their conditioning interfaces differ (\cref{fig:interfaces}).
Bernini re-encodes its plan through a second MLLM pass into contextual hidden states before concatenating them with UMT5 embeddings.
\ours feeds normalized visual tokens directly into the synthesizer's cross-attention.
We audit cross-attention signal flow and inference-time causal control across \texttt{Bernini-Diffusers} v1, v2 (official dual-expert inference with 25 planning steps and 5 ViT denoising steps), and \ours.

\paragraph{Cross-attention signal anatomy.}
Both synthesizers concatenate text, plan, and padding tokens into a shared cross-attention sequence projected by $W_k$ and $W_v$.
Across all DiT layers (40 in Bernini; 30 in \ours, including semantic time RoPE), we measure segment-wise projected value norm $\|V\|$, attention mass, upper-bound contribution $\sum w\|V\|$, and exact output norm $\|\sum wV\|$.
To test whether attention selects high-signal plan tokens, we define the routing alignment ratio
\begin{equation}
\rho_{\mathrm{align}}
= \frac{\mathbb{E}_q\!\left[\sum_{j\in\mathrm{plan}} \bar{w}_{q,j}\,\|V_j\|\right]}
       {\mathrm{mass}_{\mathrm{plan}}\cdot\overline{\|V_{\mathrm{plan}}\|}}.
\label{eq:routing_align}
\end{equation}
Values above $1$ indicate selective focus on high-norm plan tokens; values far below $1$ indicate avoidance toward near-zero-norm tokens.

\begin{figure*}[t]
\centering
\includegraphics[width=\textwidth]{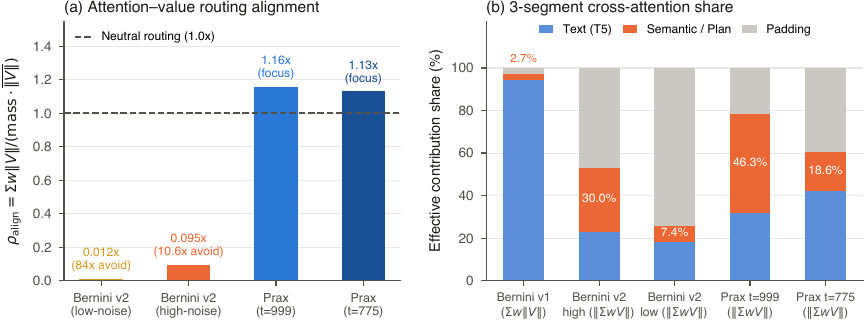}
\caption{\textbf{Cross-attention routing and contribution: \ours vs.\ Bernini v1/v2.}
(a)~Attention--value routing alignment $\rho_{\mathrm{align}}$: Bernini v2 avoids high-norm plan tokens ($10.6\times$--$84\times$ below neutral), and \ours focuses selectively ($1.13\times$--$1.16\times$).
(b)~Layer-averaged 3-segment effective contribution share across Text, Semantic/Plan, and Padding.}
\label{fig:supp_bernini_attn}
\end{figure*}

\Cref{tab:supp_bernini_attn} and \cref{fig:supp_bernini_attn} reveal two bypass regimes in Bernini despite comparable key norms across segments ($\|K\|\approx 10\text{--}11$).
In Bernini v1, planner values collapse toward $W_v$'s null space ($\|V_{\mathrm{plan}}\|=0.013 \approx \|V_{\mathrm{pad}}\|=0.011$), contributing only $2.7\%$ of $\sum w\|V\|$ despite absorbing $41.9\%$ of attention mass as a sink.
In Bernini v2, connector warmup raises mean $\|V_{\mathrm{plan}}\|$ ($8.66$ in the high-noise expert; $4.95$ in the low-noise expert), yet cross-attention routes planner mass onto near-zero-norm tokens, reducing effective signal by $10.6\times$ at high noise ($\rho_{\mathrm{align}}=0.095\times$) and $84\times$ at low noise ($\rho_{\mathrm{align}}=0.012\times$, leaving only $7.4\%$ exact output share).
In contrast, \ours maintains active value norms ($\|V_{\mathrm{plan}}\|=5.50$) and positive routing alignment ($\rho_{\mathrm{align}}=1.16\times$ at $t=999$, $1.13\times$ at $t=775$).
Padding absorbs unused mass ($91.1\%\text{--}93.9\%$), and direct visual tokens supply $46.3\%$ of exact output norm at early structure formation ($t=999$, exceeding T5's $32.0\%$) before tapering to $18.6\%$ at $t=775$ for text-guided refinement.

\begin{table*}[t]
\centering
\caption{\textbf{Layer-averaged cross-attention signal anatomy across Text / Plan / Pad segments.}
Key norms are similar across all models and segments ($\|K\|\approx 10\text{--}11$).
Bernini v1 collapses planner values into $W_v$'s null space ($\|V_{\mathrm{plan}}\| \approx \|V_{\mathrm{pad}}\|$), and Bernini v2 exhibits strong attention--value anti-correlation ($\rho_{\mathrm{align}} \ll 1$) across both high- and low-noise MoE experts.
\ours achieves positive routing alignment ($\rho_{\mathrm{align}} > 1$) and supplies the largest exact output norm share ($46.3\%$) during early structure formation ($t=999$).}
\label{tab:supp_bernini_attn}
\scriptsize
\setlength{\tabcolsep}{4pt}
\renewcommand{\arraystretch}{1.14}
\begin{tabular*}{\textwidth}{@{\extracolsep{\fill}}lccccc@{}}
\toprule
Model (Regime / Timestep) & $\|V\|$ (Text / Plan / Pad) & Attn.\ Mass (\%) & $\rho_{\mathrm{align}}$ & $\sum w\|V\|$ (\%) & $\|\sum wV\|$ (\%) \\
\midrule
Bernini v1 & 2.880 / 0.013 / 0.011 & 10.6 / 41.9 / 47.5 & 0.96$\times$ & 94.3 / 2.7 / 3.0 & -- \\
Bernini v2 (high-noise, $t=999$) & 3.375 / 8.661 / 0.028 & 1.3 / 9.3 / 89.4 & 0.095$\times$ & 26.3 / 34.0 / 39.7 & 23.0 / 30.0 / 47.0 \\
Bernini v2 (low-noise, $t=500$) & 2.405 / 4.949 / 0.027 & 0.9 / 9.5 / 89.6 & 0.012$\times$ & 23.5 / 11.5 / 65.0 & 18.3 / 7.4 / 74.3 \\
\midrule
\rowcolor{ourlight}
\ours (step 0, $t=999$) & 3.608 / \textbf{5.502} / 0.047 & 6.3 / 2.6 / 91.1 & \textbf{1.16$\times$} & 43.5 / \textbf{41.6} / 14.9 & 32.0 / \textbf{46.3} / 21.6 \\
\rowcolor{ourlight}
\ours (step 10, $t=775$) & 3.608 / \textbf{5.502} / 0.047 & 5.6 / 0.5 / 93.9 & 1.13$\times$ & 56.4 / 17.6 / 26.0 & 42.0 / 18.6 / 39.5 \\
\bottomrule
\end{tabular*}
\end{table*}

\paragraph{Inference-time causal perturbations.}
Under fixed diffusion seeds and original T5 prompts $P_{\mathrm{orig}}$, we test two perturbations: \emph{No-Plan} (disabling the semantic/planner branch) and \emph{Prompt-Mismatch} (passing a contradictory prompt $P_{\mathrm{mis}}$ to the MLLM planner with $P_{\mathrm{orig}}$ unchanged for T5).
Alongside baseline divergence (PSNR$\downarrow$, LPIPS$\uparrow$, DINO$\downarrow$), we measure semantic steering with CLIP text--video similarity (CLIP-T, ViT-L/14-336):
\begin{equation}
\mathrm{Steer}
= \Delta\mathrm{CLIP}(P_{\mathrm{mis}}) - \Delta\mathrm{CLIP}(P_{\mathrm{orig}}),
\label{eq:steer_margin}
\end{equation}
where $\Delta\mathrm{CLIP}(P) = \mathrm{CLIP}(\mathrm{Mismatch}, P) - \mathrm{CLIP}(\mathrm{Baseline}, P)$.

\begin{figure*}[t]
\centering
\includegraphics[width=\textwidth]{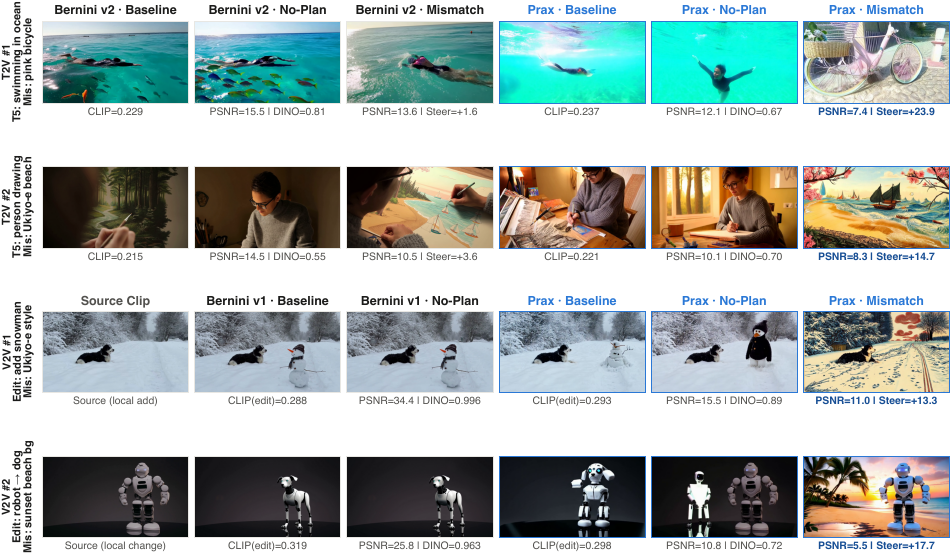}
\caption{\textbf{Qualitative causal perturbations on T2V and V2V.}
Top two rows (T2V): under contradictory MLLM prompts (\emph{Mismatch}, labeled \emph{Mis}), Bernini v2 continues following the original T5 prompt (swimmer in ocean, person drawing), and \ours executes the mismatched semantic plan (pink bicycle, Ukiyo-e coastal beach).
Bottom two rows (V2V): zeroing Bernini v1's planner leaves outputs nearly pixel-identical to baseline (PSNR up to $34.4$\,dB, DINO $0.996$).
Zeroing \ours's semantic sequence degrades edit fidelity, and mismatched plans cleanly steer global style and background.
PSNR is in dB; \emph{Steer} is CLIP-T Steering Margin ($\times 100$).}
\label{fig:supp_bernini_visual}
\end{figure*}

As shown in \cref{tab:supp_bernini_causal} and \cref{fig:supp_bernini_visual}, Bernini v2 largely follows T5 under contradictory plans on matched T2V prompts ($N=2$), yielding a Steering Margin of $+2.61$ (with original-prompt CLIP rising from $0.222$ to $0.235$).
On the same pair, \ours reaches $+19.29$ ($7.4\times$ higher) and lowers Mismatch DINO to $0.165$ (vs.\ $0.558$).
Across all 16 T2V prompts, \ours averages $+20.00$ (positive on 16/16 prompts, range $+8.3$ to $+32.1$).
On V2V editing, disabling Bernini v1's planner leaves outputs nearly identical to baseline (PSNR $30.08$\,dB, DINO $0.979$, $\Delta\mathrm{CLIP}_{\mathrm{edit}}=+0.05$).
Disabling \ours's semantic sequence lowers edit CLIP-T by $2.35$ points ($0.279 \to 0.256$) with visible quality loss, and mismatched plans steer edits with a $+15.29$ margin.

\begin{table*}[t]
\centering
\caption{\textbf{Inference-time causal perturbations on T2V generation and V2V editing.}
Lower PSNR/DINO and higher LPIPS against baseline indicate stronger reliance on the semantic branch.
\emph{Steer} denotes CLIP-T Steering Margin ($\times 100$, \cref{eq:steer_margin}); higher values confirm stronger semantic control over T5.
Matched $N=2/3$ sets serve as targeted causal probes against Bernini v1/v2, while \ours stability is additionally verified across the full $N=16$ T2V suite (positive on 16/16 prompts).}
\label{tab:supp_bernini_causal}
\scriptsize
\setlength{\tabcolsep}{3pt}
\renewcommand{\arraystretch}{1.14}
\begin{tabular*}{\textwidth}{@{\extracolsep{\fill}}lccccccc@{}}
\toprule
 & \multicolumn{3}{c}{No-Plan vs.\ Baseline} & \multicolumn{3}{c}{Prompt-Mismatch vs.\ Baseline} & Semantic Control \\
\cmidrule(lr){2-4}\cmidrule(lr){5-7}\cmidrule(lr){8-8}
Model \& Evaluation Set & PSNR$\downarrow$ & LPIPS$\uparrow$ & DINO$\downarrow$ & PSNR$\downarrow$ & LPIPS$\uparrow$ & DINO$\downarrow$ & Steer ($\times 100$)$\uparrow$ \\
\midrule
\multicolumn{8}{@{}l}{\textit{(a) Text-to-Video Generation}} \\
Bernini v2 (matched, $N=2$) & 15.04 & 0.451 & 0.680 & 12.04 & 0.567 & 0.558 & $+$2.61 \\
\rowcolor{ourlight}
\ours (matched, $N=2$) & \textbf{11.13} & \textbf{0.542} & 0.686 & \textbf{7.86} & \textbf{0.777} & \textbf{0.165} & \textbf{$+$19.29} \\
\rowcolor{ourlight}
\ours (full suite, $N=16$) & \textbf{10.99} & \textbf{0.599} & \textbf{0.624} & \textbf{8.16} & \textbf{0.745} & \textbf{0.269} & \textbf{$+$20.00} \\
\midrule
\multicolumn{8}{@{}l}{\textit{(b) Video-to-Video Editing}} \\
Bernini v1 ($N=2$) & 30.08 & 0.020 & 0.979 & -- & -- & -- & -- \\
\rowcolor{ourlight}
\ours ($N=3$) & \textbf{12.10} & \textbf{0.369} & \textbf{0.742} & \textbf{6.62} & \textbf{0.747} & \textbf{0.526} & \textbf{$+$15.29} \\
\bottomrule
\end{tabular*}
\end{table*}

\paragraph{Scope.}
Under co-training with random plan masking, a re-encoded pathway alongside a 14B T5-conditioned DiT can be bypassed via value collapse (v1) or routing anti-correlation (v2), consistent with Bernini's strong backbone capacity in \cref{tab:t2v_reference,tab:openve}.
This inference-time audit covers T2V and standard V2V editing and does not preclude training-time regularization benefits or stronger planner use in reference-guided video editing outside our scope.

\subsection{Validation Loss vs.\ Video Quality}
\label[appendix]{sec:supp_loss}

\begin{figure}[t]
\centering
\includegraphics[width=\columnwidth]{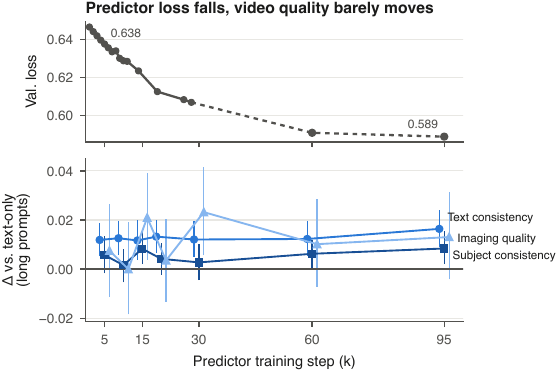}
\caption{\textbf{Lower predictor loss does not reliably improve synthesized videos.}
Validation loss and VBench score differences relative to text-only conditioning.}
\label{fig:loss}
\end{figure}

We evaluate predictor checkpoints at 5k, 10k, 15k, 20k, 30k, 60k, and 95k steps on long-prompt VBench.
Across this schedule, validation loss decreases monotonically from 0.638 to 0.589.
Relative to the 5k checkpoint, no checkpoint up to 60k significantly changes any of the three metrics.
At 95k steps, text consistency improves by only 0.017\sig\ at $w_z=5$ and by 0.005 at $w_z=1$ (95\% CI marginally includes zero).
\Cref{fig:loss} shows that lower feature-space validation loss does not reliably translate into higher video quality.

\subsection{Text--Feature Association}
\label[appendix]{sec:supp_association}
\label{sec:space}

The \emph{text--feature association spectrum} measures local alignment between text prompts and visual features.
For each principal direction $k$, we compare feature variance among eight nearest neighbors in text-embedding space against eight random clips:
\begin{equation}
\pi_k=1-
\frac{\operatorname{Var}_{\mathrm{text\text{-}nn},k}}
     {\operatorname{Var}_{\mathrm{random},k}} .
\label{eq:plannability}
\end{equation}
Positive values indicate lower visual variance among text neighbors than among random clips; negative values indicate higher variance.
Directions with zero reference variance are excluded.
As summarized in \cref{tab:association_summary}, global clip-level directions show far stronger text association than fixed spatial token positions.

\begin{table}[t]
\centering
\caption{\textbf{Text--feature neighborhood association.}
Summaries of the text--feature association statistic across feature aggregations.}
\label{tab:association_summary}
\small
\begin{tabular*}{\columnwidth}{@{\extracolsep{\fill}}lc@{}}
\toprule
Feature aggregation & Association \\
\midrule
Clip, leading ten principal components & 0.50 \\
Clip, all principal components & 0.28 \\
Fixed spatial token positions & 0.05 \\
\bottomrule
\end{tabular*}
\end{table}

\subsection{Temporal Probes}
\label[appendix]{sec:supp_temporal_probes}

\paragraph{Context use.}
On 16 clips, we generate the next group three times: (i) original history and noise, (ii) original history and resampled head noise, and (iii) another clip's history and original noise.
We report mean token-wise cosine distance ($1-\cos$) relative to the first run (\cref{tab:analysis_cosine}).
Redrawing head noise shifts predictions by 0.30, nearly matching history replacement (0.29).
This sensitivity motivates coupled semantic sampling.

\begin{table}[t]
\centering
\caption{\textbf{Next-group sensitivity.}
Change either history or head noise and measure deviation from the original prediction using mean token-wise cosine distance ($1-\cos$).}
\label{tab:analysis_cosine}
\small
\setlength{\tabcolsep}{4pt}
\begin{tabular*}{\columnwidth}{@{\extracolsep{\fill}}llc@{}}
\toprule
History & Head noise & $1-\cos$ \\
\midrule
Fixed & Resampled & 0.30 \\
Replaced & Fixed & 0.29 \\
\bottomrule
\end{tabular*}
\end{table}

\begin{figure}[t]
\centering
\includegraphics[width=\columnwidth]{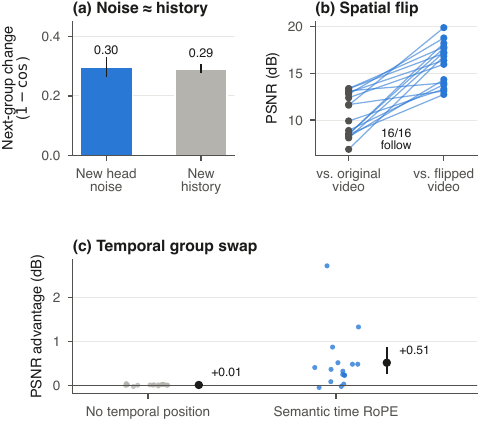}
\caption{\textbf{Probes of semantic sampling and synthesis.}
(a) Redrawing noise and replacing history change the next group by similar amounts.
(b) Videos synthesized from flipped tokens achieve higher PSNR against the flipped target.
(c) Temporal positions increase the PSNR advantage of the correct group order over the swapped order.}
\label{fig:probes}
\end{figure}

\paragraph{Flip and swap.}
We extract oracle semantic tokens from horizontally mirrored videos (flip) or exchange groups 1 and 2 (swap), then synthesize videos with matched prompts and noise.
PSNR is measured at $1/8$ resolution against original and transformed targets on 16 clips (\cref{tab:analysis_psnr}, \cref{fig:probes}).
Under spatial mirroring, PSNR against the mirrored target beats the original target on all 16 clips by a mean margin of 5.54\,dB.
Without temporal positions, original and group-swapped outputs are nearly identical (43.8\,dB mutual PSNR; 0.01\,dB target margin).
Adding semantic time RoPE raises the correct-order margin to 0.51\,dB (positive on 14/16 clips).

\begin{table}[t]
\centering
\caption{\textbf{Synthesizer controls.}
(a)~Score the output conditioned on mirrored semantic tokens against each target.
(b)~Report PSNR(correct order) minus PSNR(swapped order) against the same target.
Scores are in dB, at $1/8$ resolution on 16 videos.}
\label{tab:analysis_psnr}
\small
\setlength{\tabcolsep}{4pt}
\begin{tabular*}{\columnwidth}{@{\extracolsep{\fill}}lcc@{}}
\toprule
\multicolumn{3}{@{}l}{\textbf{(a) Spatial mirroring}} \\
 & \multicolumn{2}{c@{}}{PSNR $\uparrow$ vs. target video} \\
\cmidrule(l){2-3}
Input semantic sequence & Original & Mirrored \\
\midrule
Mirrored & 10.54 & \textbf{16.08} \\
\midrule
\addlinespace[2pt]
\multicolumn{3}{@{}l}{\textbf{(b) Temporal group swap}} \\
\multicolumn{2}{@{}l}{Semantic time RoPE} & $\Delta$PSNR $\uparrow$ \\
\midrule
\multicolumn{2}{@{}l}{\(\times\)} & 0.01 \\
\multicolumn{2}{@{}l}{\(\checkmark\)} & \textbf{0.51} \\
\bottomrule
\end{tabular*}
\end{table}

\subsection{Semantic Grid Resolution at 480p}
\label[appendix]{sec:supp_resolution}

The predictor outputs semantic tokens on a $352\times192$ frame grid ($3\times6\times11=198$ post-merger tokens).
The final synthesizer renders $832\times480$ videos.
\Cref{tab:supp_resolution} evaluates reconstruction on 24 held-out 480p clips using matched prompts and synthesizer noise.
In (a), for a 480p synthesizer trained on coarse tokens, oracle tokens improve PSNR by 3.71\sig\,dB over text-only conditioning.
Predicted tokens improve PSNR by 0.43\sig\,dB, capturing 12\% of the oracle gain (16\% in DINO similarity).
The oracle--prediction gap is therefore far larger than the effect of semantic grid resolution.
In (b), two synthesizers share initialization, data, and 3k training steps, differing only in semantic grid resolution.
Native 480p semantic tokens ($3\times15\times26=1{,}170$ post-merger tokens) raise oracle reconstruction PSNR by 1.32\sig\,dB.
This gap explains why fine-grained local edits (e.g., Local Add and Local Remove on OpenVE-Bench) remain bounded by the $352\times192$ semantic grid.

\begin{table}[t]
\centering
\caption{\textbf{Semantic grid resolution} (24 held-out clips, 480p targets).}
\label{tab:supp_resolution}
\small
\setlength{\tabcolsep}{4pt}
\begin{tabular}{l cccc}
\toprule
Condition & PSNR$\uparrow$ & SSIM$\uparrow$ & LPIPS$\downarrow$ & DINO$\uparrow$ \\
\midrule
\multicolumn{5}{@{}l}{\textit{(a) Synthesizer trained with 352$\times$192 tokens}} \\
Text-only & 9.07 & 0.326 & 0.722 & 0.612 \\
Oracle tokens & 12.79 & 0.384 & 0.473 & 0.856 \\
Predicted tokens & 9.51 & 0.305 & 0.712 & 0.652 \\
\midrule
\multicolumn{5}{@{}l}{\textit{(b) Oracle tokens; matched training per grid resolution}} \\
352$\times$192 tokens & 12.37 & 0.378 & 0.466 & 0.863 \\
480p tokens & \textbf{13.69} & \textbf{0.435} & \textbf{0.392} & \textbf{0.904} \\
\bottomrule
\end{tabular}
\end{table}

\subsection{Semantic Guidance}
\label[appendix]{sec:supp_guidance}

We decouple text and semantic guidance as
\begin{equation}
v=v_\varnothing+w_c(v_c-v_\varnothing)
+w_z(v_{c,z}-v_c),
\label{eq:guidance}
\end{equation}
where $v_\varnothing$, $v_c$, and $v_{c,z}$ are unconditional, text-only, and text-plus-semantics predictions.
All main experiments use $w_c=5$ and $w_z=1$.
In \cref{tab:supp_guidance}, moderate semantic guidance ($w_z=1$) captures the text-consistency gain without amplifying predictor errors at larger $w_z$.

\begin{table}[t]
\centering
\caption{\textbf{Semantic guidance scale $w_z$.}
Score differences relative to text-only conditioning ($w_c=5$) on VBench short prompts (synthesizer at 1k steps).}
\label{tab:supp_guidance}
\small
\setlength{\tabcolsep}{4pt}
\begin{tabular}{lccc}
\toprule
Condition & Imaging$\uparrow$ & Text cons.$\uparrow$ & Subject$\uparrow$ \\
\midrule
Semantics, $w_z=0.5$ & $-$0.028 & $+$0.013 & $-$0.008 \\
Semantics, $w_z=1$ & $+$0.048 & $+$0.059 & $+$0.033 \\
Semantics, $w_z=1.5$ & $+$0.038 & $+$0.019 & $+$0.014 \\
Semantics, $w_z=2.5$ & $+$0.022 & $+$0.005 & $-$0.051 \\
Semantics, $w_z=5$ (joint) & $+$0.022 & $+$0.003 & $-$0.064 \\
\bottomrule
\end{tabular}
\end{table}

\section{Qualitative Results and Limitations}
\label[appendix]{sec:supp_qualitative}

We provide additional qualitative results on T2V generation (\cref{sec:supp_qual_t2v}), V2V editing (\cref{sec:supp_qual_v2v}), and visual ablations (\cref{sec:supp_qual_ablation}), followed by failure cases, limitations, and broader impact (\cref{sec:supp_limitations}).

\subsection{Text-to-Video Generation}
\label[appendix]{sec:supp_qual_t2v}

\begin{figure*}[p]
\centering
\includegraphics[width=\textwidth]{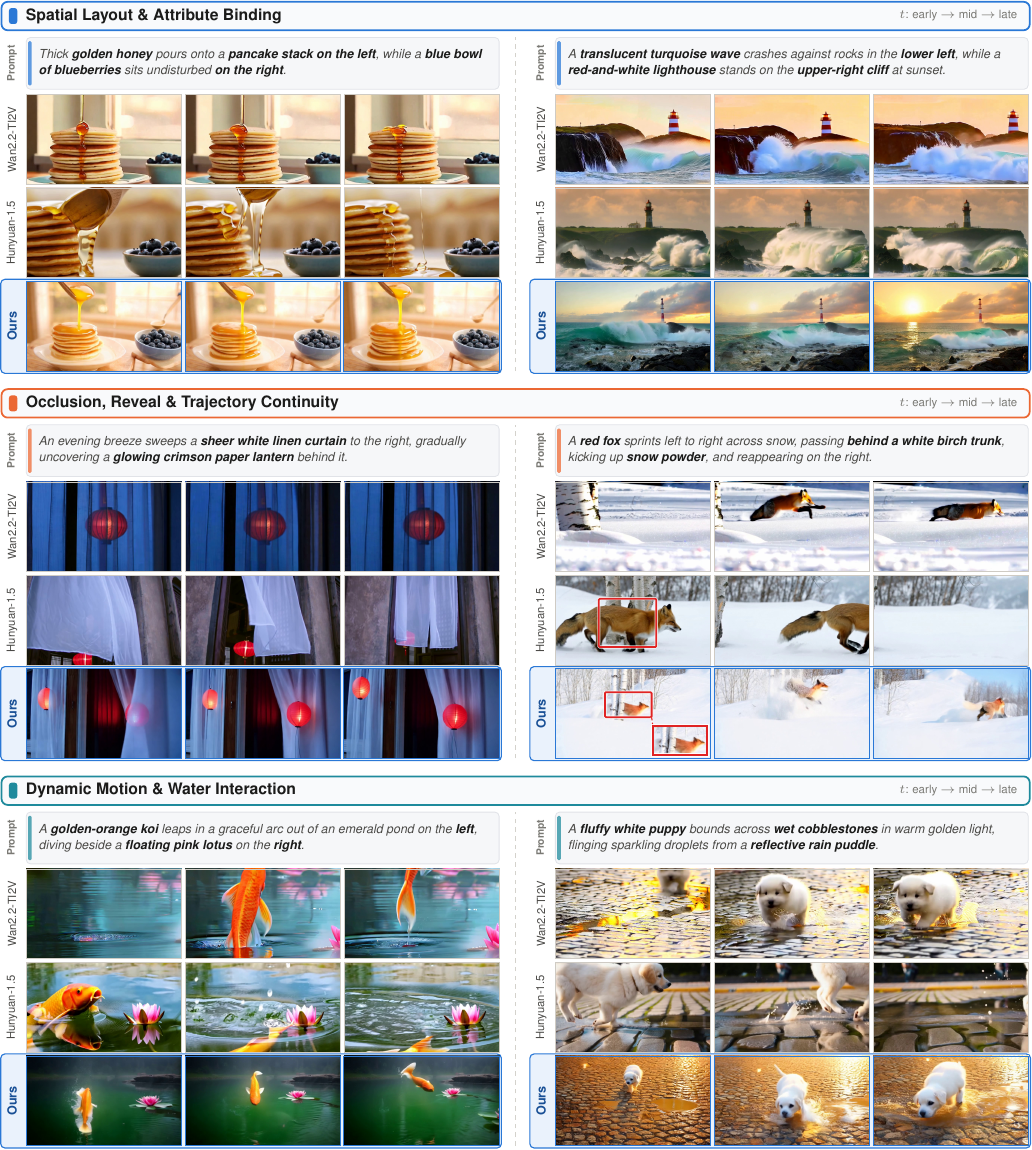}
\caption{\textbf{Additional qualitative T2V comparisons (Part 1: multi-constraint prompts).}
Three ordered frames per 121-frame (5.0\,s, $832\times 480$) clip from Wan2.2-TI2V (5B), HunyuanVideo-1.5 (8.3B, labeled Hunyuan-1.5), and \ours (Ours, 5B) across spatial layout, occlusion/reveal, and water interaction.
Red boxes and the zoomed inset in the fox example highlight foreground vs.\ behind-trunk occlusion.}
\label{fig:supp_t2v}
\end{figure*}

\begin{figure*}[p]
\centering
\includegraphics[width=\textwidth]{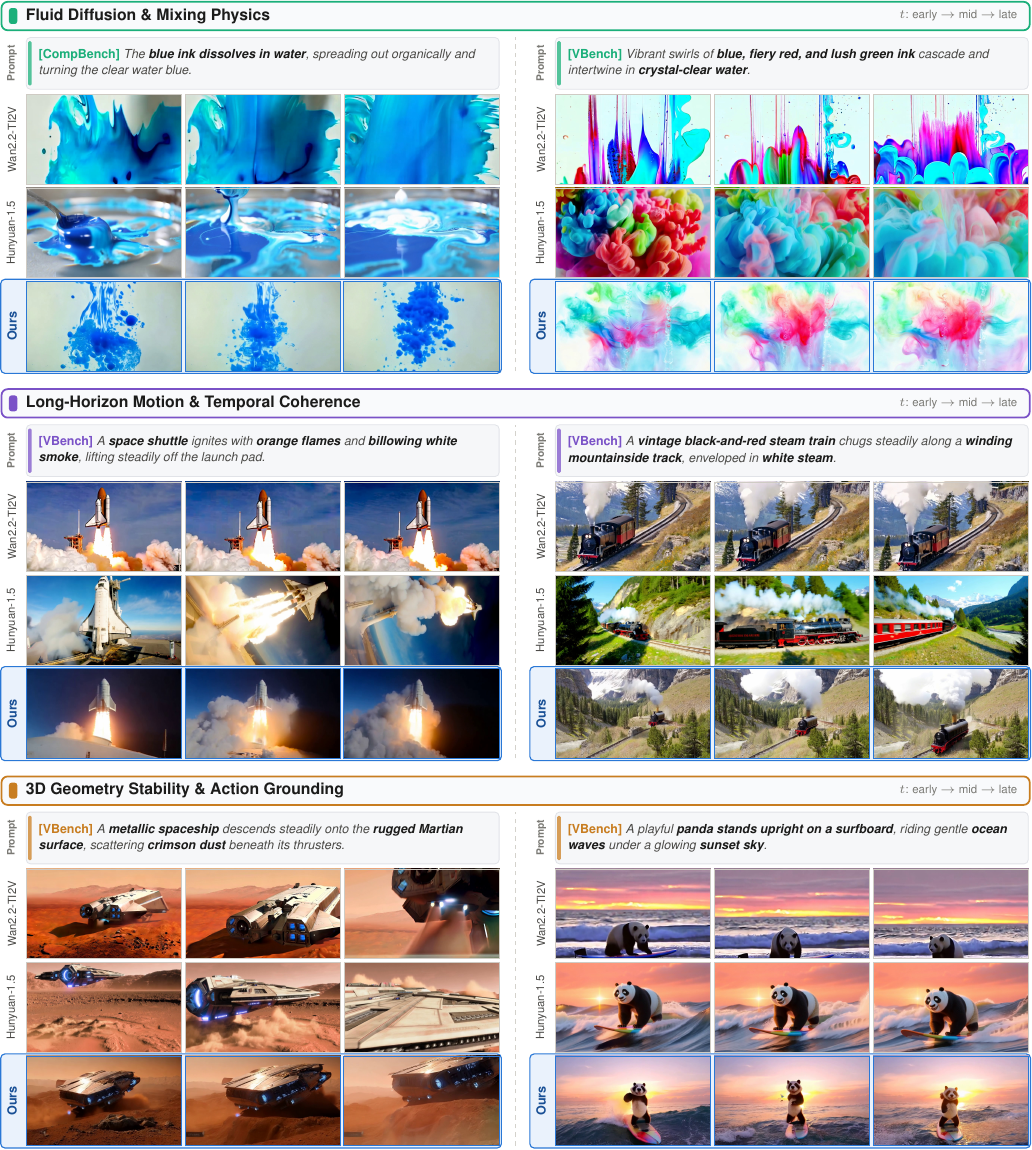}
\caption{\textbf{Additional qualitative T2V comparisons (Part 2: T2V-CompBench and VBench prompts).}
121-frame (5.0\,s, $832\times 480$) clips across fluid mixing, long-horizon motion, and 3D geometry with action grounding.
\ours maintains steady motion, consistent shape, and grounded poses; baselines often freeze, jump-cut, deform geometry, or miss the requested action.}
\label{fig:supp_t2v_bench}
\end{figure*}

\Cref{fig:supp_t2v,fig:supp_t2v_bench} compare \ours (5B) with Wan2.2-TI2V~\cite{wan2025wan} (5B) and HunyuanVideo-1.5~\cite{wu2025hunyuanvideo15technicalreport} (8.3B) on 12 five-second clips ($121$ frames, $832\times 480$, 24\,fps).

\Cref{fig:supp_t2v} tests multi-constraint prompts.
\ours follows left--right layout and attribute binding (honey on the left pancake stack, blueberries intact on the right; wave on the lower left, lighthouse on the upper right).
It also handles occlusion cleanly: the curtain parts to reveal the lantern, and the fox passes behind the birch trunk.
On water scenes, the leaping koi and splashing puppy stay well framed throughout the clip.
By contrast, Wan2.2-TI2V often freezes or crops the subject.
HunyuanVideo-1.5 frequently breaks spatial constraints, such as placing the fox in front of the trunk or losing the subject mid-clip.

\Cref{fig:supp_t2v_bench} shows prompts from T2V-CompBench~\cite{sun2025t2vcompbench} and VBench~\cite{huang2024vbench}.
\ours generates realistic ink mixing, steady long-horizon motion (shuttle ascent and steam train), stable 3D geometry on the Mars lander, and an upright surfing panda.
Wan2.2-TI2V stays nearly static on the shuttle and train, while HunyuanVideo-1.5 suffers from jump cuts and shape morphing.
Both baselines also fail to render the panda's upright posture, placing it on all fours.

\subsection{Instruction-Guided Video-to-Video Editing}
\label[appendix]{sec:supp_qual_v2v}

\begin{figure*}[p]
\centering
\includegraphics[width=\textwidth]{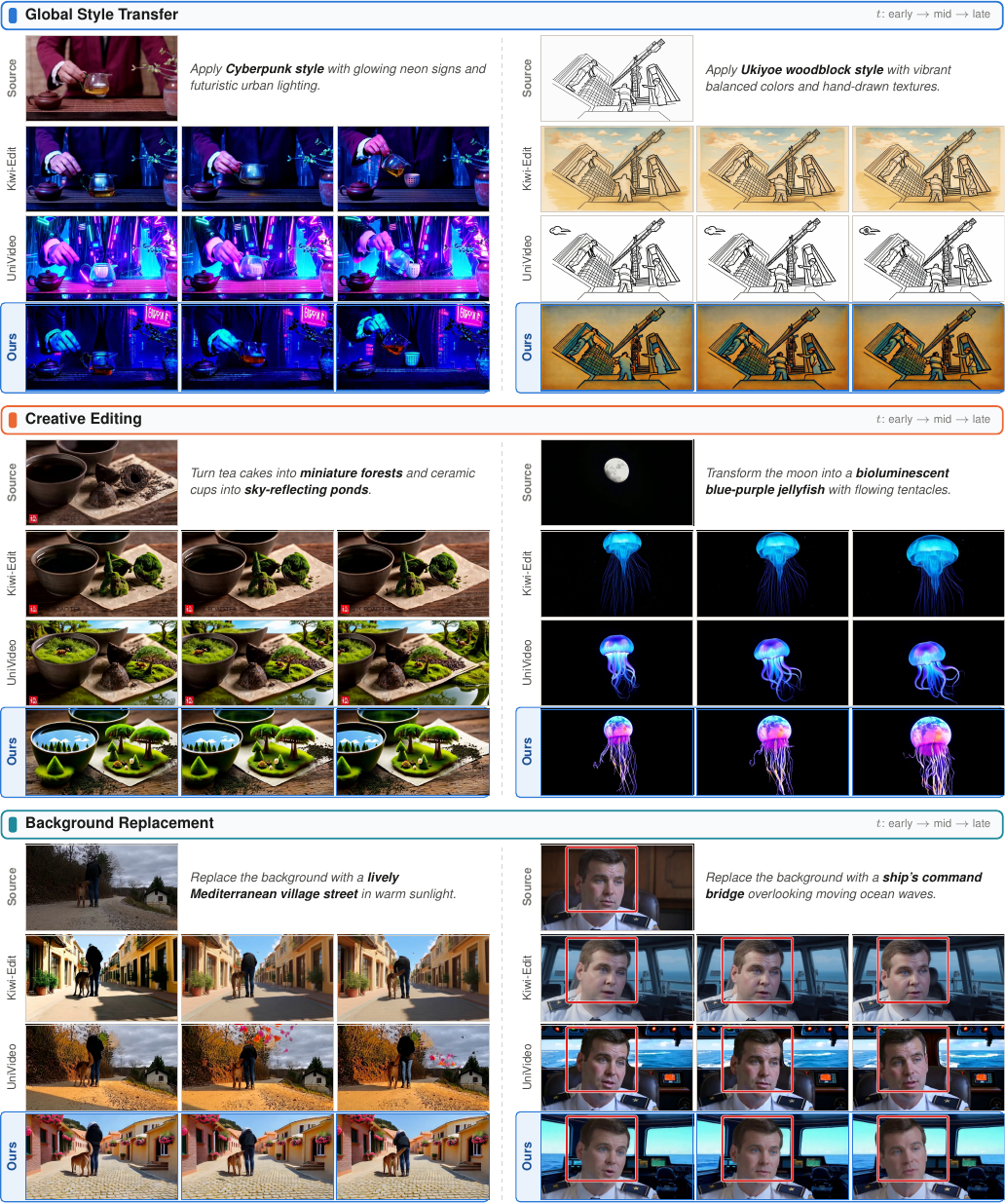}
\caption{\textbf{Additional qualitative V2V comparisons (Part 1: global style, creative editing, and background replacement).}
Each example shows a source frame and condensed instruction above three ordered frames from Kiwi-Edit, UniVideo, and \ours (Ours).
Red boxes in the command-bridge example highlight foreground identity preservation.}
\label{fig:supp_v2v}
\end{figure*}

\begin{figure*}[t]
\centering
\includegraphics[width=\textwidth]{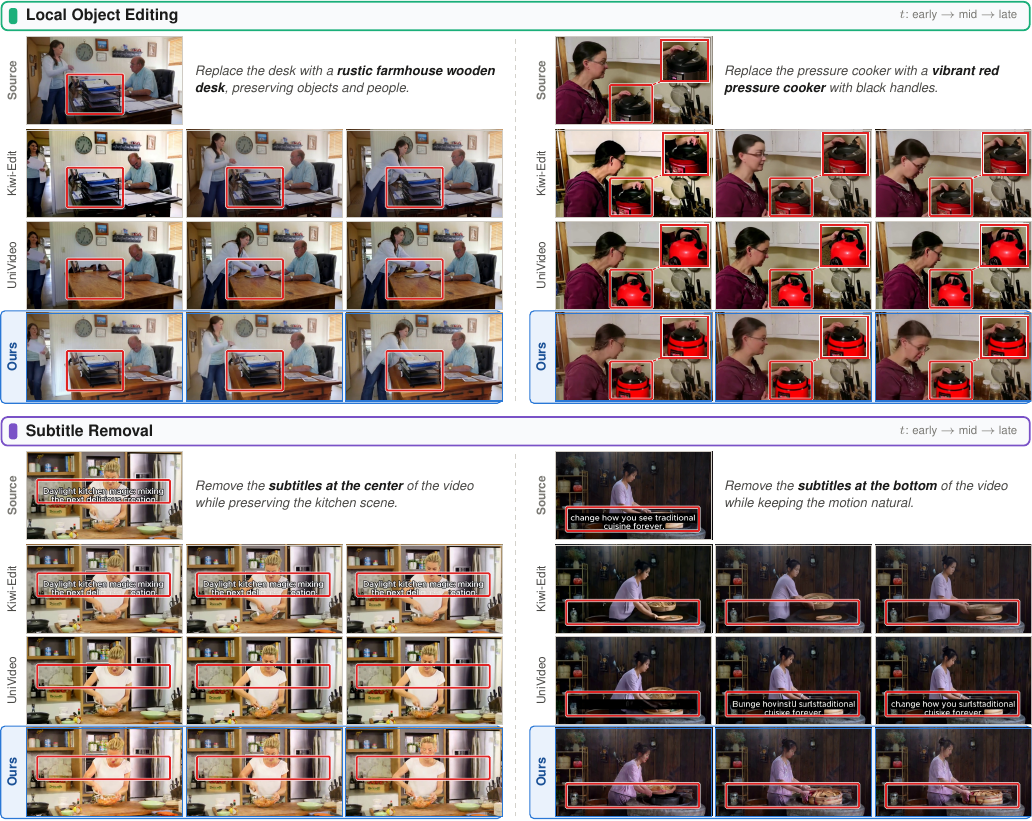}
\caption{\textbf{Additional qualitative V2V comparisons (Part 2: local object editing and subtitle removal).}
\ours restricts edits to the target object and removes subtitles cleanly across positions.
Kiwi-Edit leaves residual text (left), and UniVideo hallucinates garbled text (right).
Red boxes and zoomed insets highlight the preserved desk organizer, pressure-cooker handles, and subtitle regions.}
\label{fig:supp_v2v_local}
\end{figure*}

\Cref{fig:supp_v2v,fig:supp_v2v_local} compare \ours with Kiwi-Edit~\cite{kiwiedit} and UniVideo~\cite{wei2025univideo} on five OpenVE-Bench categories under matched inputs.

On global style transfer, creative editing, and background replacement (\cref{fig:supp_v2v}), \ours applies the target edit while keeping the source layout and foreground subjects intact.
Kiwi-Edit often under-edits or shifts identity.
UniVideo tends to alter unrequested regions or fail on complex backgrounds.

On local editing and subtitle removal (\cref{fig:supp_v2v_local}), \ours edits only the target object (desk or pressure cooker) and removes subtitles cleanly at both center and bottom positions.
Kiwi-Edit leaves residual text behind, and UniVideo hallucinates garbled characters or shifts surrounding objects.

\subsection{Visual Ablations of HAS and TSA}
\label[appendix]{sec:supp_qual_ablation}

\begin{figure*}[t]
\centering
\includegraphics[width=\textwidth]{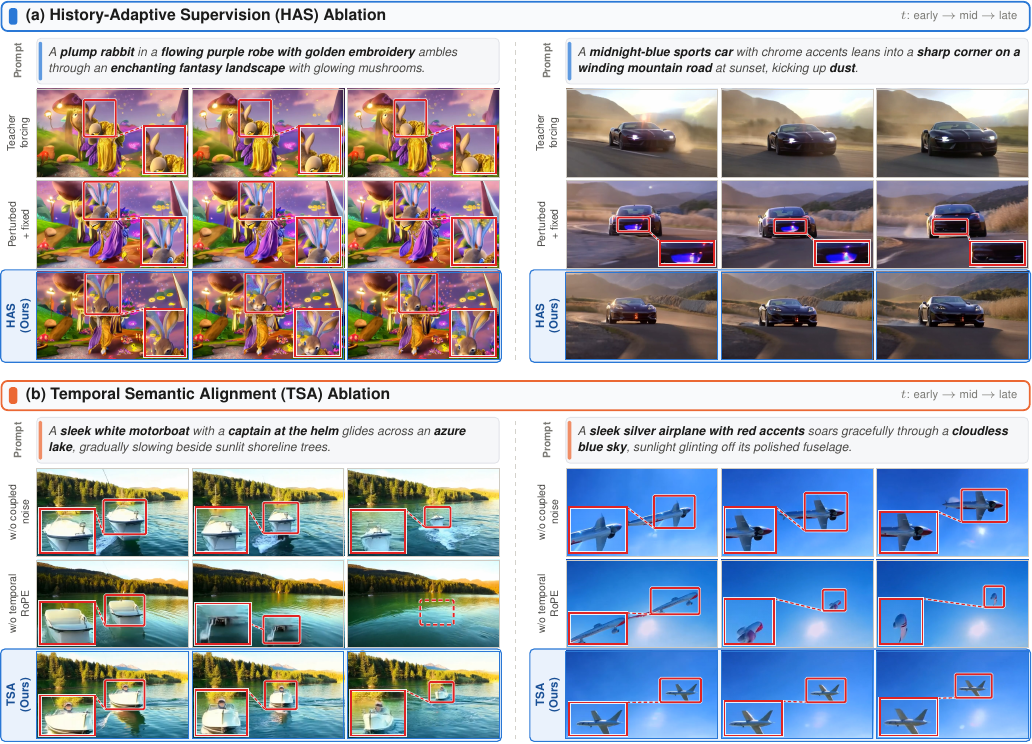}
\caption{\textbf{Qualitative ablations of HAS and TSA at 480p.}
All variants use the same 5B synthesizer, prompt, seed, and diffusion noise.
(a)~HAS ablation (\cref{tab:has_ablation}): teacher forcing and fixed-target perturbation ($\lambda=0$) cause shape distortion or flickering artifacts; HAS ($\lambda=1$) produces clean structure and smooth motion.
(b)~TSA ablation (\cref{tab:tsa_ablation}): removing coupled noise ($\rho=0$) causes shape drift, and removing semantic time RoPE makes subjects vanish or break apart mid-clip; full TSA keeps them stable.
Red boxes and zoomed insets highlight local artifacts and subject integrity (the dashed box marks a vanished subject).}
\label{fig:supp_ablations}
\end{figure*}

\Cref{fig:supp_ablations} shows 480p qualitative ablations of HAS and TSA, corresponding to \cref{tab:has_ablation,tab:tsa_ablation}.
All variants in each example share the prompt, base seed, and synthesizer noise.

In \cref{fig:supp_ablations}(a), teacher forcing collapses the rabbit's shape and stalls motion.
On the car prompt, it washes out the scene and misses the road curve.
Perturbing the history with fixed targets ($\lambda=0$) recovers coarse structure but still leaves artifacts, such as split rabbit ears and a flickering glow on the rear bumper.
HAS ($\lambda=1$) avoids these artifacts and keeps both subjects coherent across frames.

In \cref{fig:supp_ablations}(b), removing coupled noise ($\rho=0$) causes visible drift: the boat loses its captain and wake stability, and the airplane's wings warp across frames.
Removing semantic time RoPE is more severe: the boat dissolves into the water and the airplane breaks apart mid-clip.
Full TSA keeps both objects intact and stable throughout the clip.

\subsection{Failure Cases, Limitations, and Ethics}
\label[appendix]{sec:supp_limitations}

\begin{figure*}[t]
\centering
\includegraphics[width=\textwidth]{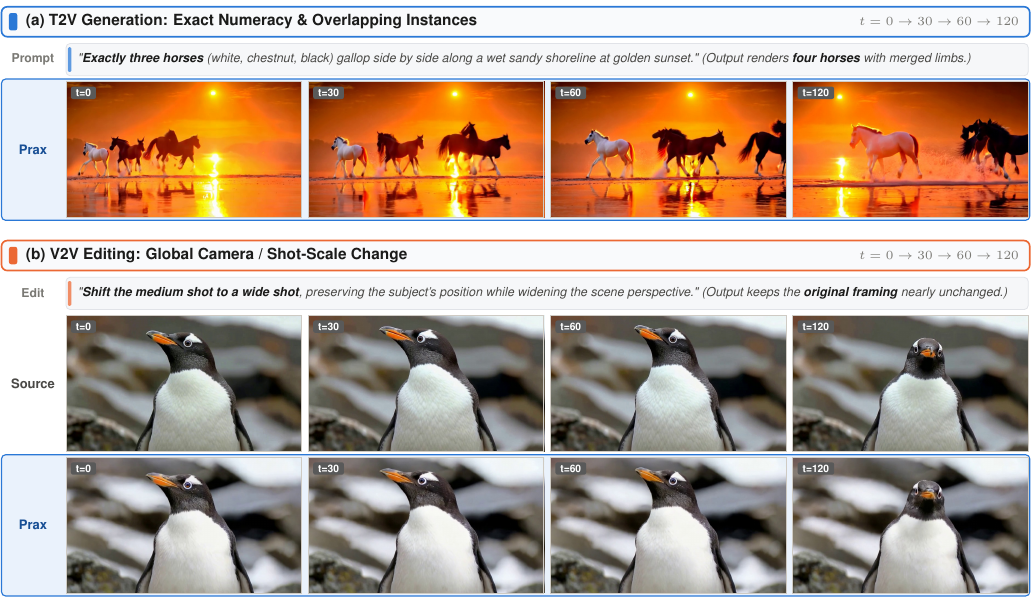}
\caption{\textbf{Representative failure cases of \ours.}
(a)~T2V generation: exact counting with overlapping instances can drift in number and merge limbs.
(b)~V2V editing: global shot-scale changes tend to preserve the original framing due to limited camera-editing data during training.}
\label{fig:supp_failure_cases}
\end{figure*}

\paragraph{Failure cases and limitations.}
\Cref{fig:supp_failure_cases} shows two representative failure cases.
In T2V generation (\cref{fig:supp_failure_cases}(a)), exact counting with overlapping subjects can drift in number or merge limbs under our coarse $352\times192$ semantic grid (which also bounds small-object local edits, \cref{sec:supp_resolution}).
In V2V editing (\cref{fig:supp_failure_cases}(b)), global camera and shot-scale changes tend to preserve the source framing mainly because such camera-editing data is lacking in our training mixture.
Addressing these limitations---along with extending beyond 5-second horizons---is largely a matter of further scaling model capacity, training data coverage, and semantic resolution.

\paragraph{Broader impact and ethics.}
Controllable text-to-video generation and instruction-guided video editing can assist creative production, prototyping, and visual storytelling, but also carry dual-use risks of deceptive media, non-consensual likeness manipulation, and synthetic misinformation, as well as biases inherited from web-scale training data.
\ours is developed strictly for academic research rather than direct consumer deployment.
Practical downstream applications should incorporate input--output safety filtering, provenance watermarking or content credentials to clearly mark synthetic and edited footage, and systematic bias auditing.
All human preference evaluations in \cref{sec:supp_user_study} were conducted on anonymized public benchmark clips with voluntary evaluators and collected no personally identifiable information.

\end{document}